\documentclass[10pt,twocolumn,letterpaper]{article}

\usepackage[pagenumbers]{cvpr}    % arXiv version
\usepackage{amsmath}
\usepackage{amssymb}
\usepackage{xspace}
\usepackage{pifont}
\usepackage{dblfloatfix}

\newcommand{\methodname}{BIRD\xspace}
\newcommand{\methodfull}{Boundary--Interior Residual Decomposition\xspace}

\usepackage{adjustbox}
\usepackage{booktabs}
\usepackage{multirow}
\usepackage{colortbl}

\definecolor{bestc}{RGB}{248,214,167}
\definecolor{secondc}{RGB}{246,241,170}
\definecolor{failgray}{RGB}{235,235,235}

\providecommand{\best}{}
\providecommand{\second}{}
\renewcommand{\best}[1]{\textbf{#1}}
\renewcommand{\second}[1]{\underline{#1}}

\usepackage{algorithm}
\usepackage{algpseudocode}

\usepackage{cuted}
\usepackage{caption}

\definecolor{cvprblue}{rgb}{0.21,0.49,0.74}
\usepackage[pagebackref,breaklinks,colorlinks,allcolors=cvprblue]{hyperref}

\def\paperID{}
\def\confName{3DV\xspace}
\def\confYear{2027\xspace}

\title{Position Matters in the Overlap:\\
Analyzing Chunk Alignment for Long RGB Sequences}

\author{Hanna Bae, Sojeong Song, Gyojin Han, Sungjae Choi, Junmo Kim\\
Korea Advanced Institute of Science and Technology, South Korea\\
{\tt\small\{hannabae, akqjq4985, hangj0820, sungjae579, junmo.kim\}@kaist.ac.kr}
}

\begin{document}
\maketitle
\begin{strip}
\centering
\vspace{-0.5em}
\includegraphics[width=0.9\linewidth]{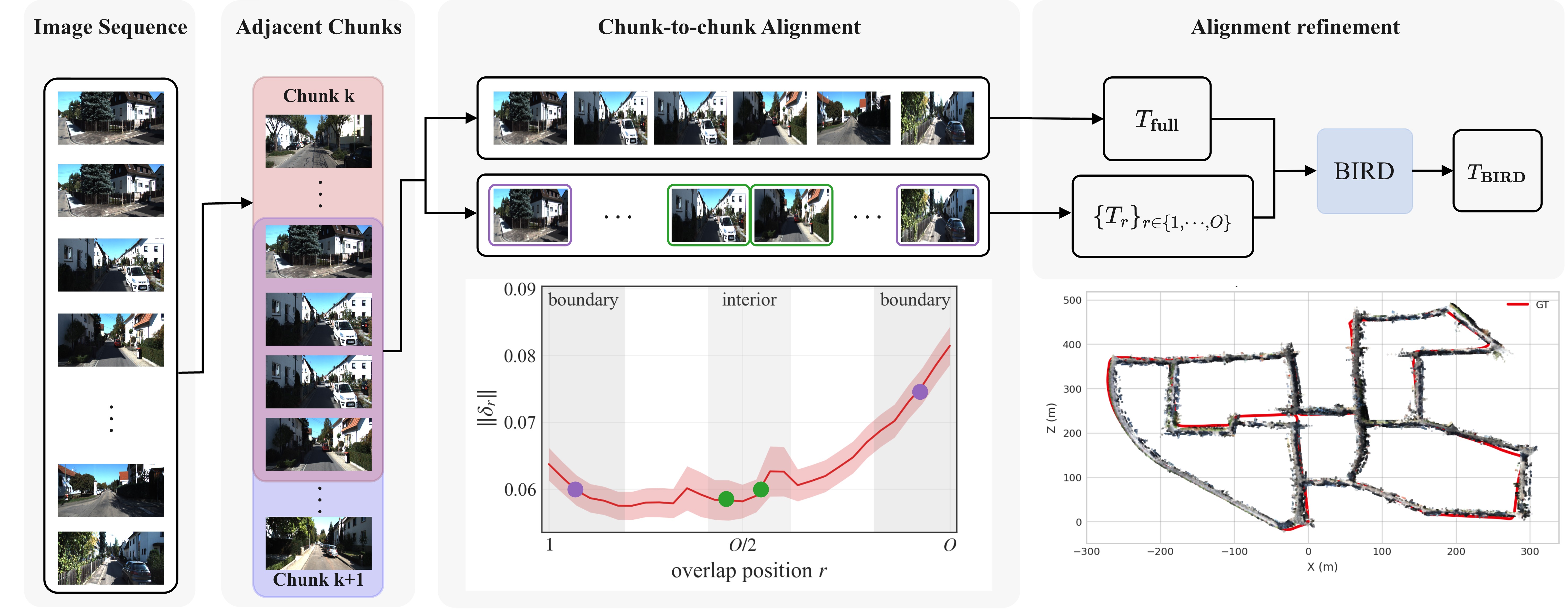}

\captionsetup{hypcap=false}
\captionof{figure}{
\textbf{Overview of overall framework.}
A long image sequence is divided into overlapping chunks, and adjacent chunks are aligned by estimating a full-overlap alignment $T_{\mathrm{full}}$ over their shared overlap.
We analyze the contribution of each overlap position by estimating a per-frame alignment $T_r$ and measuring its residual $\delta_r$ with respect to $T_{\mathrm{full}}$.
The residual magnitude $\|\delta_r\|$ is lower in the interior (green) and higher near the boundaries (purple), revealing a boundary-interior contrast.
Based on this position-dependent pattern, \methodname~refines $T_{\mathrm{full}}$ to produce more globally consistent long-sequence reconstructions.
}
\label{fig:teaser}
\captionsetup{hypcap=true}

\end{strip}

% -------------------------------------------------------------------------
% Abstract
% -------------------------------------------------------------------------
\begin{abstract}
Estimating dense geometry and camera parameters from image sequences has shifted from classical multi-stage pipelines toward feed-forward models. However, scaling such models to long sequences remains challenging as memory and computational costs grow rapidly with sequence length.
A common solution partitions the sequence into overlapping chunks, reconstructs each independently, and aligns adjacent chunks over their shared overlap, making chunk alignment critical to global reconstruction quality.
Existing methods improve this alignment by selecting or weighting reliable correspondences or favoring context-balanced overlap regions.
However, how alignments induced by individual overlap positions differ and relate to the full-overlap alignment has not been quantitatively characterized. We therefore analyze how individual overlap positions relate to the full-overlap alignment. We observe a consistent position-dependent residual pattern and find that residual directions remain informative across the overlap, while reliable magnitude estimates are concentrated in interior positions. 
Motivated by this, we propose BIRD, which decomposes the overlap into per-position alignments, aggregates directional estimates across the full overlap, and estimates magnitudes from interior positions. These components are combined into a single $\mathrm{Sim}(3)$ correction to refine the full-overlap alignment without additional feed-forward inference.
% Motivated by this, we propose \methodname, which aggregates directional estimates across the full overlap, estimates magnitudes from interior positions, and combines them into a single $\mathrm{Sim}(3)$ correction without any additional feed-forward inference. 
Integrated into VGGT-Long and SwiftVGGT, BIRD improves trajectory accuracy on KITTI Odometry, the Waymo Open Dataset, and Virtual KITTI~2, reducing ATE on KITTI by 
18.7\% for VGGT-Long and 9.7\% for SwiftVGGT.
\end{abstract}
% -------------------------------------------------------------------------
% Main paper
% -------------------------------------------------------------------------
\vspace{-2em}
\section{Introduction}
Estimating dense 3D geometry and camera trajectories from image sequences is a fundamental problem in computer vision, with applications in autonomous driving~\cite{nuscenes}, robotics~\cite{droidslam, elasticfusion}, and augmented reality~\cite{nerf, ariadigitaltwin, kinectfusion, dtam}. While traditional SfM and SLAM pipelines~\cite{orbslam, colmap} rely on feature matching and iterative geometric optimization, recent feed-forward 3D reconstruction models~\cite{dust3r,mast3r,vggt} directly predict camera parameters and dense 3D geometry from uncalibrated images. However, scaling such multi-view models to long sequences remains challenging, as their memory and computational costs grow rapidly with the number of input frames~\cite{speed3r,vggtt3,incvggt,streamvggt,infinitevggt,retrievevggt,spark3r}.

Long-sequence 3D reconstruction has therefore been approached through streaming methods~\cite{spann3r,cut3r,ttt3r,streamvggt,infinitevggt} and chunk-based pipelines~\cite{vggtlong,swiftvggt,vggtmotion,vggtbridge}. We focus on the latter, which divide a sequence into overlapping chunks, reconstruct each independently, and align adjacent chunks through their shared overlap. Because each chunk is reconstructed in its own local coordinate frame, the accuracy of the global reconstruction depends critically on the quality of this chunk alignment.

Since neighboring chunks are reconstructed independently, their shared 3D correspondences may be inconsistent. Existing methods improve robustness by weighting correspondences according to confidence, selecting more reliable points, or restricting alignment to more stable overlap regions~\cite{vggtlong,swiftvggt,vggtmotion}. Recent work further shows that the geometry predicted for the same frame can vary with temporal context, motivating the use of context-balanced regions near the overlap center~\cite{vggtmotion}. This suggests that overlap position can systematically affect chunk alignment. However, how the alignments induced by individual overlap positions differ and relate to the full-overlap alignment has not been quantitatively characterized.

We therefore analyze how individual frame positions contribute to the full-overlap alignment. We estimate a per-frame alignment using only the frame pair at each overlap position and measure its residual against the full-overlap alignment.
% For every overlap frame, we estimate a per-frame transform from that frame alone and compare it against the full-overlap trans
% full-overlap alignment estimated from all overlap frames by measuring residuals between each per-frame transform and the full-overlap alignment. 
Across datasets and chunking configurations, boundary frames consistently show larger residuals, while interior frames remain closer to the full-overlap alignment. 
A larger residual, however, does not by itself imply a worse alignment, because the full-overlap estimate is not the ground-truth. To assess whether each overlap position captures the drift of the full-overlap estimate, we measure two residuals relative to the full-overlap alignment. The first is the per-frame residual at the given overlap position, and the second is the residual to the ground-truth alignment. We decompose both residuals into direction and magnitude. We find that the per-frame residual directions are aligned with the ground-truth residual direction across overlap positions, whereas reliable magnitude estimates are concentrated in interior frames.

Motivated by this analysis, we propose \textbf{BIRD}, a lightweight refinement module that aggregates per-frame residual directions across the overlap and estimates the correction magnitude from the more reliable interior frames. These components are combined into a single $\mathrm{Sim}(3)$ update to refine the full-overlap alignment. BIRD requires no additional feed-forward inference and does not modify the underlying reconstruction model or chunking strategy.

We evaluate BIRD on VGGT-Long~\cite{vggtlong} and SwiftVGGT~\cite{swiftvggt} across KITTI Odometry, the Waymo Open Dataset, and Virtual KITTI~2. BIRD consistently improves trajectory accuracy, reducing ATE on KITTI Odometry by 18.7\% for VGGT-Long and 9.7\% for SwiftVGGT. Our contributions are summarized as follows.
\begin{itemize}
\item We provide a systematic analysis of how individual overlap positions relate to the full-overlap alignment, identifying a consistent position-dependent residual pattern across datasets and chunking configurations.

\item We show that per-position alignments provide a stronger basis for refinement than the tested joint-solve weighting strategies, while residual direction and magnitude exhibit complementary positional reliability.

\item Based on these findings, we propose BIRD, which combines directional cues across the overlap with magnitude estimates from interior positions without additional feed-forward inference.
\end{itemize}

\section{Related Work}
\label{sec:related}

\paragraph{Feed-forward 3D reconstruction.}
\label{sec:related:ff}
Recent feed-forward 3D reconstruction methods aim to replace classical multi-stage SfM/MVS pipelines~\cite{colmap,colmap_mvs} by directly predicting 3D geometry and camera parameters from uncalibrated images. DUSt3R~\cite{dust3r} introduced dense point map regression from image pairs, while MASt3R~\cite{mast3r} extended this paradigm with dense local features for 3D-grounded matching. Subsequent works expanded feed-forward reconstruction to multi-view settings, either by jointly processing multiple views in a single forward pass~\cite{fast3r,vggt,pi3,mapanything} or by maintaining and updating recurrent scene representations as frames arrive~\cite{cut3r,ttt3r,info3r}. However, the computational and memory costs of jointly processing all frames limit scalability, making it difficult to process long image sequences in a single forward pass.
\paragraph{Chunk alignment for long-sequence 3D reconstruction.}
\label{sec:related:ctc}
Long-sequence 3D reconstruction has been approached through streaming architectures that maintain recurrent or cached representations~\cite{spann3r,cut3r,ttt3r,streamvggt,infinitevggt}, as well as chunk-based pipelines that divide a sequence into overlapping chunks, reconstruct each independently, and align adjacent chunks through their shared overlap. We focus on the latter.

VGGT-Long~\cite{vggtlong} estimates a relative $\mathrm{Sim}(3)$ transform from shared overlap correspondences using confidence-weighted IRLS, while SwiftVGGT~\cite{swiftvggt} improves efficiency by selecting reliable points and applying single-step SVD. Beyond point-level reliability, VGGT-Motion~\cite{vggtmotion} accounts for temporal-context variation by selecting context-balanced anchor regions near the overlap center.

These methods show that overlap correspondences are not uniformly reliable and that temporal context can affect chunk alignment. However, such differences are primarily used to select, weight, or restrict the correspondences and regions used for alignment. We instead quantitatively analyze how alignments induced by individual overlap positions differ and relate to the full-overlap alignment.

\section{Preliminaries}
\label{sec:prelim}

% We introduce the chunk-and-align formulation that underlies
% our analysis~\cite{vggtlong, swiftvggt}.
% We first formalize the chunk-and-align formulation used in VGGT-based long-sequence reconstruction and define the residual quantities used in our analysis~\cite{vggtlong,swiftvggt}.

% \paragraph{Chunk-and-align pipelines.}
We first review the chunk-and-align pipeline considered in this work, as used in recent long-sequence feed-forward geometry methods such as VGGT-Long and SwiftVGGT~\cite{vggtlong,swiftvggt}, and define the alignment transforms used in our analysis. Given an image sequence $\mathcal{I}=\{I_1,\dots,I_N\}$, the sequence is partitioned into overlapping chunks $\mathcal{C}_k$ of $L$ consecutive frames, with adjacent chunks $\mathcal{C}_k$ and $\mathcal{C}_{k+1}$ sharing $O$ frames. Each chunk is reconstructed independently in its own local coordinate system. In the pipelines considered here, each chunk is anchored to its first frame, with the predicted camera poses, point maps, and confidence maps expressed relative to that reference frame.
% Because adjacent chunks have different reference frames,
% their predictions must be aligned before the sequence
% can be assembled into a global reconstruction.
% Because
% adjacent chunks have different reference frames, their
% predictions are expressed in different coordinate systems
% and must be aligned before the sequence can be assembled
% into a global reconstruction.
\vspace{-0.5em}
\paragraph{Full-overlap alignment.}
We now formalize the chunk-to-chunk alignment between
$\mathcal{C}_k$ and $\mathcal{C}_{k+1}$.
Let $r \in \{1,\dots,O\}$ index the overlap frames and
$\mathcal{V}_r$ denote the valid pixel correspondences at frame
$r$. For pixel $p \in \mathcal{V}_r$, let $\mathbf{P}_{k}^{r}(p)$
and $\mathbf{P}_{k+1}^{r}(p)$ denote the 3D points
predicted for the same pixel by $\mathcal{C}_k$ and
$\mathcal{C}_{k+1}$, expressed in their respective
reference frames. The full-overlap alignment estimates a
single $\mathrm{Sim}(3)$ transform from all overlap
correspondences:
\begin{equation}
T_{\mathrm{full}}
=
\operatorname*{arg\,min}_{T \in \mathrm{Sim}(3)}
\sum_{r=1}^{O}
\sum_{p \in \mathcal{V}_r}
w_r(p)\,\rho\!\left(
T\,\mathbf{P}_{k+1}^{r}(p),
\,
\mathbf{P}_{k}^{r}(p)
\right),
\label{eq:tfull}
\end{equation}
where $w_r(p)$ is a per-correspondence weight and $\rho$
is a registration loss. The correspondence set $\mathcal{V}_r$, weights $w_r(p)$, and loss $\rho$ are pipeline-specific. VGGT-Long uses all valid correspondences with confidence-based weights and solves with iteratively reweighted least squares (IRLS) under a Huber loss. SwiftVGGT restricts $\mathcal{V}_r$ to a
reliability-filtered subset, sets $w_r(p)\equiv 1$, and
solves with a single closed-form Umeyama step.
$T_{\mathrm{full}}$ is not a directly observed relative
pose, but an indirect estimate obtained by aligning
model-predicted point maps over the shared overlap frames.
\vspace{-1.0em}
\paragraph{Per-frame alignment.}
To analyze how individual overlap frames contribute to
$T_{\mathrm{full}}$, we define a per-frame alignment
$T_r$ by restricting Eq.~\eqref{eq:tfull} to overlap
frame $r$:
\begin{equation}
T_r
=
\operatorname*{arg\,min}_{T \in \mathrm{Sim}(3)}
\sum_{p \in \mathcal{V}_r}
w_r(p)\,\rho\!\left(
T\,\mathbf{P}_{k+1}^{r}(p),
\,
\mathbf{P}_{k}^{r}(p)
\right).
\label{eq:tr}
\end{equation}
We measure the residual of $T_r$ with respect to
$T_{\mathrm{full}}$ in the $\mathrm{Sim}(3)$ tangent
space:
\begin{equation}
\delta_r
=
\log\!\left(T_r T_{\mathrm{full}}^{-1}\right)
=
(\mathbf{t}_r,\boldsymbol{\omega}_r,\sigma_r)
\in \mathfrak{sim}(3),
\label{eq:delta}
\end{equation}
where $\mathbf{t}_r \in \mathbb{R}^3$,
$\boldsymbol{\omega}_r \in \mathbb{R}^3$, and
$\sigma_r \in \mathbb{R}$ are the translation, rotation,
and log-scale components, respectively.
\section{Empirical Analysis}
\label{sec:analysis}
The full-overlap alignment $T_{\mathrm{full}}$ aligns adjacent chunks by estimating a single transform from all overlap frames, without explicitly characterizing how the alignment induced by each overlap position relates to the final estimate. In this section, we make this position-dependent structure explicit. We estimate a per-frame alignment $T_r$ at each overlap position and measure its residual $\delta_r$ with respect to $T_{\mathrm{full}}$ (Eq.~\ref{eq:delta}), first analyzing how $\delta_r$ varies with position and then relating it to the ground-truth chunk-to-chunk alignment.
\begin{figure}[t]
    \centering
    \includegraphics[width=0.95\linewidth]{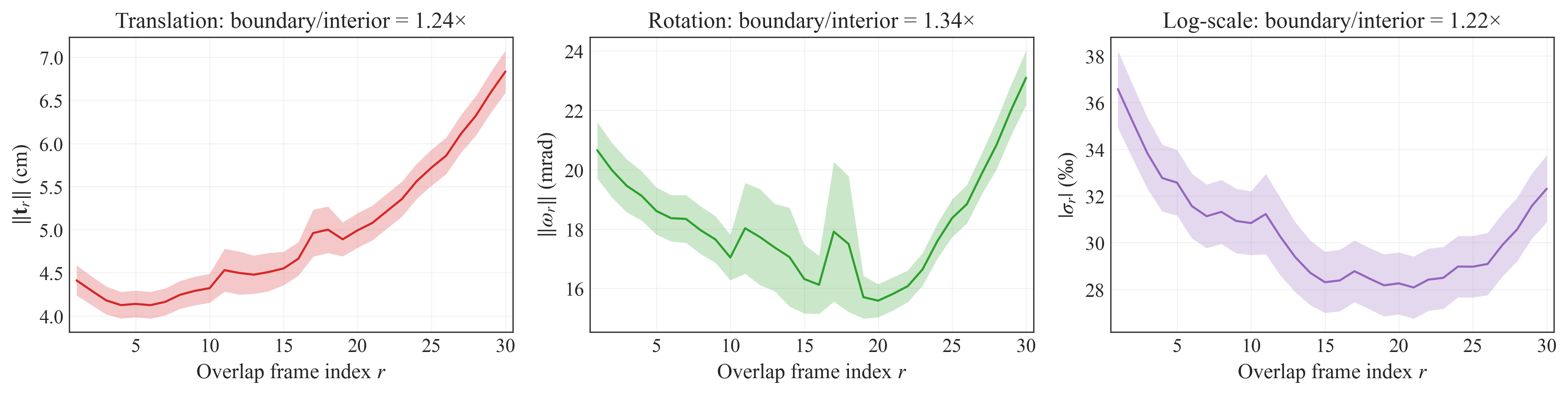}
    \caption{
    \textbf{Per-frame residual magnitudes across overlap positions.}
    On KITTI Odometry with chunk length $L=75$ and overlap size $O=30$, we plot the translation, rotation, and log-scale magnitudes of the per-frame residual $\delta_r$ across overlap positions $r$.
    Residual magnitudes are larger near both boundaries than at interior positions across all three components.
    }
    \vspace{-0.5cm}
    \label{fig:per_anchor_deviation}
\end{figure}

\subsection{Setup}
\label{sec:analysis:setup}

For this analysis, we use KITTI Odometry~\cite{kitti} and Virtual KITTI~2 (vKITTI~2)~\cite{vkitti2}, which provide real and controlled-synthetic driving sequences. We apply SwiftVGGT~\cite{swiftvggt} to these datasets with chunk size $L=75$ and overlap size $O=30$, giving 743 chunk pairs and 22{,}290 residuals $\delta_r$ in total. To examine whether the resulting residual structure persists across different chunk and overlap sizes, we also sweep the chunk size over $L\in\{60,75,90,120\}$ at $O=30$ and the overlap size over $O\in\{30,45,60\}$ at $L=75$.
\subsection{Position dependence of alignment residuals}
\label{sec:analysis:structure}
With the per-frame alignment defined above, we measure the residual $\delta_r$ at each overlap position and analyze its translation, rotation, and log-scale components separately. Consistent with the intuition that overlap position affects the alignment, these magnitudes are larger near the two overlap boundaries and smaller at interior positions, as shown in Fig.~\ref{fig:per_anchor_deviation}. This pattern holds across all three components.

\begin{figure}[t]
    \centering
    \includegraphics[width=0.95\linewidth]{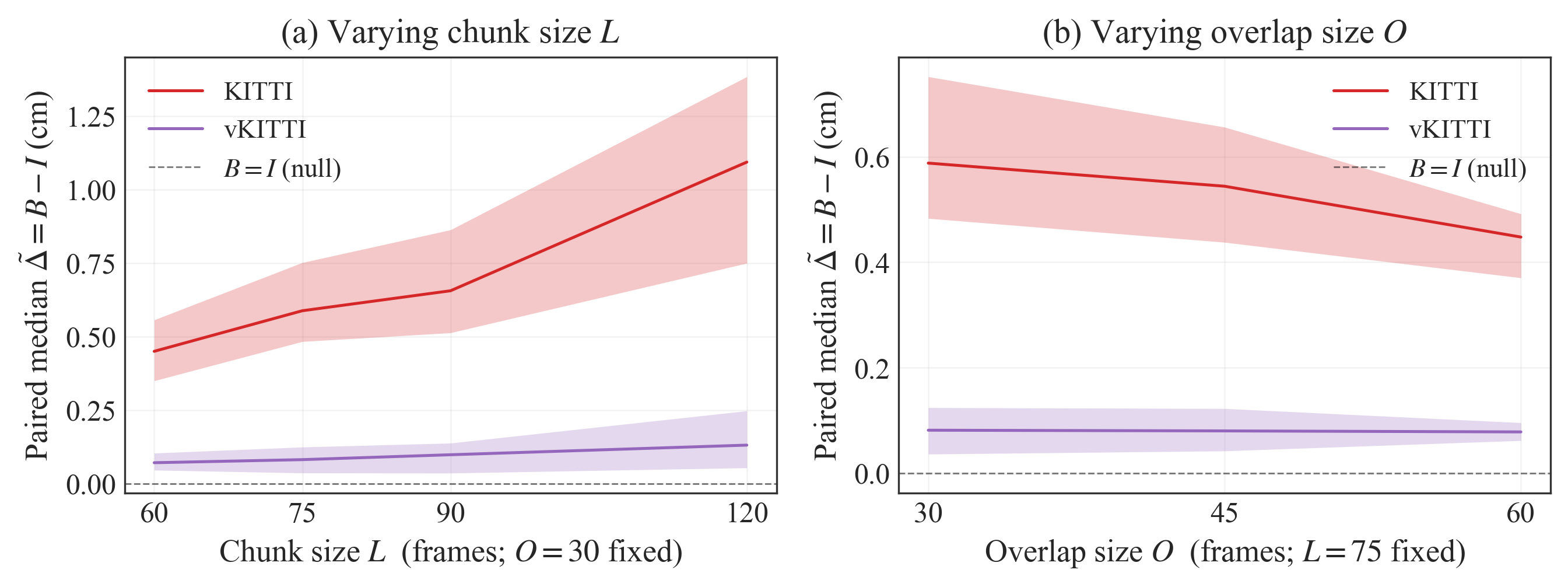}
    \caption{
\textbf{Boundary-interior contrast across chunking configurations.}
Median paired difference $\Delta=\mathrm{median}(B-I)$ on KITTI and vKITTI~2 when varying chunk size $L$ (left) and overlap size $O$ (right).
The contrast remains positive across all configurations.
}
    \label{fig:sweep}
    \vspace{-1.0em}
\end{figure}

These results show that alignment residuals are not position-independent 
around $T_{\mathrm{full}}$, but vary systematically with position within the overlap. To check whether this contrast is specific to a chunking configuration, we repeat the measurement under varying chunk and overlap sizes.
We partition the overlap into five equal bands of $O/5$ positions and define the first and last bands as the boundary region $B$ and the central band as the interior region $I$, with the two remaining bands serving as a gap that separates $B$ from $I$ on each side. 
% For the main configuration ($O=30$), each band spans six positions.
For each configuration, we measure the median paired difference $\Delta=\mathrm{median}(B-I)$ between boundary and interior residual magnitudes. 
As shown in Fig.~\ref{fig:sweep}, $\Delta$ stays positive across all tested chunk and overlap sizes on both KITTI and vKITTI~2, indicating that the boundary-interior contrast is a general property of the overlap rather than specific to the $(L=75, O=30)$ configuration.

\subsection{Relation to the ground-truth correction}
\label{sec:analysis:residual}
To determine whether the positional structure of $\delta_r$ is useful for refining $T_{\mathrm{full}}$, we compare it against the residual of the ground-truth alignment with respect to $T_{\mathrm{full}}$. We denote the ground-truth alignment between the reference frames of two adjacent chunks by $T_{\mathrm{GT}}$, obtained from their ground-truth camera poses. Following the definition of $\delta_r$, we define the ground-truth residual as
\begin{equation}
\begin{aligned}
\delta_{\mathrm{GT}}
&= \log(T_{\mathrm{GT}}T_{\mathrm{full}}^{-1}) \\
&= (\mathbf{t}_{\mathrm{GT}},\boldsymbol{\omega}_{\mathrm{GT}},
\sigma_{\mathrm{GT}}) \in \mathfrak{sim}(3).
\end{aligned}
\label{eq:gt_offset}
\end{equation}
We compare $\delta_r$ with $\delta_{\mathrm{GT}}$ in terms of direction and translation magnitude, as the two exhibit different positional dependencies.

\paragraph{Directional agreement.}
For each region $R\in\{B,I\}$, we obtain representative translation and rotation directions by unit-normalizing the corresponding residual components, taking their component-wise median, and normalizing the resulting vector to unit length. We then measure the cosine similarity between each representative direction and the corresponding component of $\delta_{\mathrm{GT}}$.

As shown in Tab.~\ref{tab:region_analysis}, both boundary and interior regions have positive median cosine similarity for translation and rotation on both datasets. Thus, although boundary residuals have larger magnitudes relative to $T_{\mathrm{full}}$, their directions are not arbitrary and remain consistent with the ground-truth correction. For translation, combining directions from both regions further increases the fraction of chunk pairs with positive directional agreement to 75.3\% on KITTI and 73.2\% on vKITTI~2, compared with 73.3\%/72.1\% and 68.3\%/63.4\% for the boundary/interior regions separately.

\begin{figure*}[t]
    \centering
    \includegraphics[width=0.9\textwidth]{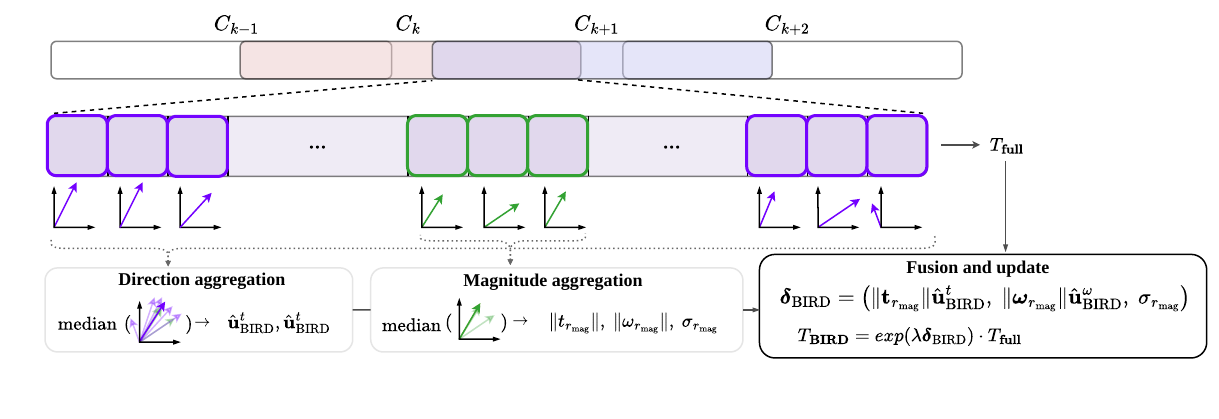}
    \vspace{-1em}
\caption{
\textbf{Overview of \methodname.}
\methodname~refines the full-overlap alignment $T_{\mathrm{full}}$ by decomposing per-frame residuals into direction and magnitude.
It aggregates directions from boundary and interior positions (purple and green), estimates residual magnitudes from interior positions only, and fuses them into $\delta_{\mathrm{BIRD}}$.
The refined alignment $T_{\mathrm{BIRD}}$ is obtained by applying the fused residual to $T_{\mathrm{full}}$ with scale $\lambda$.
}
\label{fig:method_fig}
\end{figure*}
\paragraph{Translation magnitude.}
We next compare the translation residual magnitude in each region with the translation component of $\delta_{\mathrm{GT}}$. For each region $R\in\{B,I\}$, we define
\begin{equation}
\eta_R =
|R|^{-1}
\sum_{r\in R}
\frac{\|\mathbf{t}_r\|}
     {\|\mathbf{t}_{\mathrm{GT}}\|},
\label{eq:eta}
\end{equation}
where $\eta_R=1$ indicates that the mean residual magnitude matches
$|\mathbf{t}_{\mathrm{GT}}|$, while $\eta_R>1$ indicates overestimation.

As shown in Tab.~\ref{tab:region_analysis}, the interior region has $\eta$ values closer to one, with $\eta_I=1.11$ on KITTI and $1.36$ on vKITTI~2, while the boundary region exhibits larger magnitudes, with $\eta_B=1.43$ on KITTI and $1.73$ on vKITTI~2. The boundary-interior difference is significant under a paired Wilcoxon signed-rank test~\cite{wilcoxon1945individual}, with $p<10^{-18}$ on KITTI and $p<10^{-11}$ on vKITTI~2.
\begin{table}[t]
\centering
\caption{
\textbf{Direction and magnitude relative to the ground-truth correction.}
Direction reports median cosine similarity, while magnitude reports $\eta$, where
values closer to $1$ indicate better calibration.
}
\label{tab:region_analysis}
\setlength{\tabcolsep}{3pt}
\renewcommand{\arraystretch}{1.0}
\small
\resizebox{\linewidth}{!}{%
\begin{tabular}{l cc cc cc}
\toprule
& \multicolumn{2}{c}{Translation dir.}
& \multicolumn{2}{c}{Rotation dir.}
& \multicolumn{2}{c}{Magnitude} \\
\cmidrule(lr){2-3}
\cmidrule(lr){4-5}
\cmidrule(lr){6-7}
Dataset
& $B$ & $I$
& $B$ & $I$
& $\eta_B$ & $\eta_I$ \\
\midrule
KITTI
& $+0.266$ & $+0.198$
& $+0.514$ & $+0.493$
& $1.432$ & $\mathbf{1.109}$ \\
vKITTI~2
& $+0.311$ & $+0.111$
& $+0.633$ & $+0.553$
& $1.726$ & $\mathbf{1.364}$ \\
\bottomrule
\end{tabular}%
}
\end{table}
Together, the direction and magnitude measurements reveal a clear separation between the two components of the alignment residuals. Both boundary and interior residuals have directions consistent with $\delta_{\mathrm{GT}}$, and combining the two further improves directional agreement. In contrast, interior magnitudes remain close to $\|\mathbf{t}_{\mathrm{GT}}\|$, while boundary magnitudes systematically overestimate it. This motivates combining directions from both regions while estimating the correction magnitude from interior frames alone.

\section{Method}
\label{sec:method}
% Existing chunk-and-align pipelines estimate $T_{\mathrm{full}}$ from all overlap frames at once, without accounting for the positional structure within the overlap.
Motivated by the empirical analysis, we propose \textbf{\methodname} (\methodfull), a lightweight refinement module that aggregates directions from both boundary and interior positions while estimating magnitudes from interior positions only. We illustrate the overall procedure in Fig.~\ref{fig:method_fig}.% The analysis in Sec .~\ref {sec:analysis} shows that this aggregation obscures a systematic positional structure: residual directions are informative across all overlap positions, whereas
% reliable magnitude estimates are concentrated in the interior.
% Motivated by the structure identified in the preceding analysis, 
% The adjacent chunk-alignment stage estimates a full-overlap alignment
% $T_{\mathrm{full}}$ using all frames in the shared overlap.
% BIRD refines this transform using the single-frame alignments
% $\{T_r\}_{r=1}^{O}$ computed at individual overlap positions.
% Motivated by the position-dependent behavior observed in Sec.~\ref{sec:analysis},
% BIRD estimates a residual correction by decoupling direction and magnitude:
% the direction is aggregated from selected overlap positions, while the
% magnitude is estimated from interior positions.
% Fig.~\ref{fig:method_fig} illustrates the overall procedure, and
% Supplementary Alg.~S1 provides the detailed update.

% Let $\mathcal{S}_{\mathrm{dir}}\subseteq\{1,\dots,O\}$ be the selected
% positions used for direction aggregation, and let
% $\mathcal{S}_{\mathrm{mag}}\subseteq\mathcal{I}$ be the interior positions
% used for magnitude aggregation, where $\mathcal{I}$ denotes the set of
% interior overlap positions.
% For each selected position, we compute the residual
% $\boldsymbol{\delta}_r=(\mathbf{t}_r,\boldsymbol{\omega}_r,\sigma_r)
% \in\mathfrak{sim}(3)$ according to Eq.~\ref{eq:delta}.
% The selected positions may include boundary and interior positions, while
% the magnitude positions are restricted to the interior.
Let $\mathcal{S}_{\mathrm{dir}}\subseteq\{1,\dots,O\}$ be the positions used for direction aggregation and $\mathcal{S}_{\mathrm{mag}}\subseteq I$ the interior positions used for magnitude estimation, where $I$ is the interior region.
For each position $r \in \mathcal{S}_{\mathrm{dir}} \cup \mathcal{S}_{\mathrm{mag}}$, we compute the residual $\boldsymbol{\delta}_r=(\mathbf{t}_r,\boldsymbol{\omega}_r,\sigma_r)\in\mathfrak{sim}(3)$ as defined in Eq.~\eqref{eq:delta}.

The representative translation and rotation directions
are obtained by median aggregation of unit-normalized
residuals over $\mathcal{S}_{\mathrm{dir}}$:
\begin{equation}
\begin{aligned}
\hat{\mathbf{u}}^{t}
&=
\mathtt{norm}\!\left(
\mathtt{med}_{r\in\mathcal{S}_{\mathrm{dir}}}
\frac{\mathbf{t}_r}{\|\mathbf{t}_r\|+\varepsilon}
\right), \\
\hat{\mathbf{u}}^{\omega}
&=
\mathtt{norm}\!\left(
\mathtt{med}_{r\in\mathcal{S}_{\mathrm{dir}}}
\frac{\boldsymbol{\omega}_r}{\|\boldsymbol{\omega}_r\|+\varepsilon}
\right).
\end{aligned}
\label{eq:BIRD_direction}
\end{equation}
where $\mathtt{med}$ denotes the component-wise
median and $\mathtt{norm}$ denotes normalization
to unit length. 
% The corresponding magnitudes are obtained from
% $\mathcal{S}_{\mathrm{mag}}$ in the same manner:
% \begin{align*}
% m^t &= \mathtt{med}_{r\in\mathcal{S}_{\mathrm{mag}}}
% \|\mathbf{t}_r\|, \\
% m^\omega &= \mathtt{med}_{r\in\mathcal{S}_{\mathrm{mag}}}
% \|\boldsymbol{\omega}_r\|, \\
% s &= \mathtt{med}_{r\in\mathcal{S}_{\mathrm{mag}}}\sigma_r.
% \end{align*}
The corresponding magnitudes are obtained from $\mathcal{S}_{\mathrm{mag}}$ in the same manner, with $m^t$, $m^\omega$, and $s$ defined as the medians of $\|\mathbf{t}_r\|$, $\|\boldsymbol{\omega}_r\|$, and $\sigma_r$ over $\mathcal{S}_{\mathrm{mag}}$, respectively.
The fused residual estimate is then
$\boldsymbol{\delta}_{\mathrm{BIRD}}
=(m^t\hat{\mathbf{u}}^{t},\,m^\omega\hat{\mathbf{u}}^{\omega},\,s)$.
% The corresponding magnitudes are
% estimated from $\mathcal{S}_{\mathrm{mag}}$ analogously:
% $m^t=\mathtt{med}_{r\in\mathcal{S}_{\mathrm{mag}}}
% \|\mathbf{t}_r\|$,
% $m^\omega=\mathtt{med}_{r\in\mathcal{S}_{\mathrm{mag}}}
% \|\boldsymbol{\omega}_r\|$, and
% $s=\mathtt{med}_{r\in\mathcal{S}_{\mathrm{mag}}}\sigma_r$.
% The fused residual estimate is then
% $\boldsymbol{\delta}_{\mathrm{BIRD}}
% =(m^t\hat{\mathbf{u}}^{t},\,m^\omega\hat{\mathbf{u}}^{\omega},\,s)$.
% BIRD first estimates consensus translation and rotation directions by
% median aggregation of normalized residuals:
% \begin{equation}
% \hat{\mathbf{u}}^{t}
% =
% \mathtt{norm}\!\left(
% \mathtt{med}_{r\in\mathcal{S}_{\mathrm{dir}}}
% \frac{\mathbf{t}_r}{\|\mathbf{t}_r\|+\varepsilon}
% \right),
% \qquad
% \hat{\mathbf{u}}^{\omega}
% =
% \mathtt{norm}\!\left(
% \mathtt{med}_{r\in\mathcal{S}_{\mathrm{dir}}}
% \frac{\boldsymbol{\omega}_r}{\|\boldsymbol{\omega}_r\|+\varepsilon}
% \right),
% \label{eq:BIRD_direction}
% \end{equation}
% where $\mathtt{med}$ is the component-wise median and
% $\mathtt{norm}$ denotes unit normalization.
% The corresponding magnitudes are estimated from interior positions as
% $m^t=\mathtt{med}_{r\in\mathcal{S}_{\mathrm{mag}}}\|\mathbf{t}_r\|$,
% $m^\omega=\mathtt{med}_{r\in\mathcal{S}_{\mathrm{mag}}}
% \|\boldsymbol{\omega}_r\|$, and
% $s=\mathtt{med}_{r\in\mathcal{S}_{\mathrm{mag}}}\sigma_r$.
% This gives the fused residual correction
% $\boldsymbol{\delta}_{\mathrm{BIRD}}
% =(m^t\hat{\mathbf{u}}^{t},m^\omega\hat{\mathbf{u}}^{\omega},s)$.

The refined alignment is obtained by applying this estimated residual to $T_\mathrm{full}$ as a scaled left update:
\begin{equation}
T_{\mathrm{BIRD}}
=
\exp\!\left(\lambda\boldsymbol{\delta}_{\mathrm{BIRD}}\right)
T_{\mathrm{full}},
\label{eq:t_BIRD}
\end{equation}
where $\lambda\in[0,1]$ controls the update strength, with $\lambda=0$ recovering $T_{\mathrm{full}}$ and $\lambda=1$ applying the full estimated correction. Since $\boldsymbol{\delta}_{\mathrm{BIRD}}$ is approximate, $\lambda$ acts as a damping factor to mitigate over-correction. It is fixed once per experimental setting and shared across all sequences.
\paragraph{Integration into existing pipelines.}
The proposed refinement operates only at the adjacent chunk-alignment stage, replacing $T_{\mathrm{full}}$ with $T_{\mathrm{BIRD}}$. All other components of the pipeline, including the feed-forward backbone, loop closure, and pose-graph optimization, remain unchanged, allowing the same refinement module to be integrated into different chunk-and-align pipelines without modifying their alignment design. Furthermore, the per-frame alignments at the selected positions are computed from the same overlap point maps used for full-overlap alignment, introducing no additional feed-forward inference.
% The proposed refinement operates only at the adjacent chunk-alignment stage, replacing $T_{\mathrm{full}}$ with $T_{\mathrm{BIRD}}$. All other components of the pipeline, including the feed-forward backbone, loop closure, and pose-graph optimization, remain unchanged, allowing the same refinement to be integrated into different chunk-and-align pipelines without modifying their alignment design. Furthermore, the per-frame alignments at the selected positions are computed from the same overlap point maps used for full-overlap alignment, introducing no additional feed-forward inference.
% The proposed correction operates only on the adjacent chunk-alignment
% module. It replaces the full-overlap alignment $T_{\mathrm{full}}$ with
% a corrected transform $T_{\mathrm{BIRD}}$, while leaving all other
% pipeline components unchanged, including the feed-forward backbone,
% loop closure, and pose-graph optimization. The required single-frame
% alignments $\{T_r\}_{r=1}^{O}$ are computed from the same overlap point
% maps used for full-overlap registration, so the update introduces no
% additional feed-forward inference.

% % The correction is therefore agnostic to the host registration
% % estimator. It does not alter how each single-frame alignment is solved;
% % instead, it consumes the host pipeline's alignment estimates and
% % aggregates them across overlap positions. This modular formulation
% % allows the same correction to be applied to different chunk-and-align
% % systems, with performance determined by the reliability of the
% % single-frame alignments provided by the host pipeline.
\section{Experiments}
\label{sec:exp}

\subsection{Experimental setup}
\label{sec:exp:setup}

% tables/tab_kitti.tex
\begin{table*}[t]
\centering
\caption{
\textbf{KITTI Odometry trajectory accuracy.}
ATE RMSE [m] $\downarrow$ is reported after global alignment.
The $^\dagger$ denotes sequences containing loops, and Avg* excludes sequence 01.
Rows labeled \textit{(full-transform)} follow the original SwiftVGGT protocol and are included for reference, but excluded from best/second-best highlighting.
}
\label{tab:kitti}
\setlength{\tabcolsep}{3.2pt}
\renewcommand{\arraystretch}{0.85}
\small
\resizebox{0.97\textwidth}{!}{
\begin{tabular}{l|rrrrrrrrrrr|rr}
\toprule
\textbf{Methods}
& \textbf{00$^\dagger$} & \textbf{01} & \textbf{02$^\dagger$} & \textbf{03} & \textbf{04}
& \textbf{05$^\dagger$} & \textbf{06$^\dagger$} & \textbf{07$^\dagger$}
& \textbf{08$^\dagger$} & \textbf{09$^\dagger$} & \textbf{10}
& \textbf{Avg} & \textbf{Avg*} \\
\midrule

VGGT-Motion~\cite{vggtmotion}
& \best{6.79} & 83.29 & 66.48 & \best{7.08} & \second{2.78}
& \best{7.63} & \best{4.06} & 3.72
& \best{39.93} & \best{28.77} & \second{15.35}
& \second{24.17} & \second{18.26} \\

\midrule

VGGT-Long~\cite{vggtlong}
& \second{8.65} & \second{57.17} & \second{53.31} & \second{8.92} & 4.48
& 9.78 & \second{4.67} & \best{2.64}
& 74.32 & 32.23 & 27.78
& 25.81 & 22.68 \\

\textbf{VGGT-Long + Ours}
& 8.81 & \best{51.28} & \best{45.13} & 10.35 & \best{1.73}
& \second{8.04} & 6.12 & \second{2.72}
& \second{50.71} & \second{31.29} & \best{14.57}
& \best{20.98} & \best{17.95} \\

\midrule

SwiftVGGT~\cite{swiftvggt} {\scriptsize\textit{(full-transform)}}
& 8.17 & 102.54 & 36.50 & 8.21 & 4.88
& 11.95 & 8.89 & 5.01
& 64.69 & 44.14 & 26.19
& 29.20 & 21.86 \\

SwiftVGGT + Ours {\scriptsize\textit{(full-transform)}}
& 7.52 & 91.98 & 32.02 & 6.90 & 4.45
& 11.16 & 8.64 & 5.59
& 52.42 & 39.78 & 29.52
& 26.36 & 19.80 \\

\bottomrule
\end{tabular}
}
\end{table*}
% tables/tab_waymo.tex
\begin{table*}[t]
\centering
\caption{
\textbf{Waymo Open Dataset trajectory accuracy.}
ATE RMSE [m] $\downarrow$ is reported after global alignment on
9 Waymo Open Dataset segments.
Rows labeled \textit{(full-transform)} follow the original SwiftVGGT protocol and are included for reference, but excluded from best/second-best highlighting.
}
\label{tab:waymo}

\setlength{\tabcolsep}{5pt}
\renewcommand{\arraystretch}{0.85}
\small

\resizebox{0.80\textwidth}{!}{
\begin{tabular}{l|rrrrrrrrr|r}
\toprule
\textbf{Methods}
& \textbf{163} & \textbf{183} & \textbf{315} & \textbf{346} & \textbf{371}
& \textbf{405} & \textbf{460} & \textbf{520} & \textbf{610}
& \textbf{Avg} \\
\midrule

VGGT-Motion~\cite{vggtmotion}
& \best{1.35} & \second{0.14} & \second{0.40} & 3.10 & \best{2.00}
& \best{1.08} & 2.16 & 3.93 & \second{0.12}
& \second{1.59} \\

\midrule

VGGT-Long~\cite{vggtlong}
& \second{1.78} & 0.23 & 0.46 & \second{2.99} & 3.30
& 1.30 & \second{1.60} & \best{3.43} & 0.15
& 1.69 \\

\textbf{VGGT-Long + Ours}
& \second{1.78} & \best{0.10} & \best{0.23} & \best{1.88} & \second{3.11}
& \second{1.10} & \best{1.40} & \second{3.65} & \best{0.10}
& \best{1.48} \\

\midrule

SwiftVGGT~\cite{swiftvggt} {\scriptsize\textit{(full-transform)}}
& 3.11 & 2.45 & 2.35 & 2.72 & 4.08
& 3.11 & 2.84 & 2.83 & 2.21
& 2.86 \\

SwiftVGGT + Ours {\scriptsize\textit{(full-transform)}}
& 3.33 & 2.14 & 2.32 & 2.49 & 4.31
& 2.98 & 3.03 & 2.73 & 2.23
& 2.84 \\

\bottomrule
\end{tabular}
}
\end{table*}
\paragraph{Datasets.}
We evaluate on KITTI Odometry~\cite{kitti}, Waymo Open Dataset~\cite{waymo}, and Virtual KITTI~2~\cite{vkitti2}, covering real and synthetic driving sequences of varying length and appearance. KITTI contains 11 sequences (00--10), Waymo provides 9 evaluated driving segments, and vKITTI~2 contains five synthetic scenes under six appearance conditions.
\vspace{-2.0em}
\paragraph{Metrics.}
We report ATE RMSE after global $\mathrm{Sim}(3)$ Umeyama alignment using \texttt{evo}~\cite{evo}. Following the original evaluation protocols, VGGT-Long and comparable methods use translation-only ATE, whereas SwiftVGGT uses full-transform ATE including rotation and translation. We therefore report SwiftVGGT rows separately and exclude them from best/second-best highlighting. We report sequence-wise results and their averages, with Avg* on KITTI denoting the average excluding sequence 01~\cite{vggtlong}.
\vspace{-0.4em}
\paragraph{Baselines.}
We focus the main comparison on recent chunk-and-align pipelines, including VGGT-Long~\cite{vggtlong}, SwiftVGGT~\cite{swiftvggt}, and VGGT-Motion~\cite{vggtmotion}. For VGGT-Long and SwiftVGGT, we evaluate the publicly released implementations under our setup and report our reproduced results with and without \methodname. All results in the main tables are therefore obtained from our own experiments, except for VGGT-Motion, for which we report the values from the original paper because no public implementation is available. As the original paper does not report results on Virtual KITTI~2, it is omitted from that dataset. Classical SLAM and other reconstruction methods operate under different assumptions and are therefore excluded from the main comparison. Broader baselines are provided in the Appendix.
% tables/tab_vkitti.tex
\begin{table}[t]
\centering
\caption{
\textbf{Virtual KITTI 2 trajectory accuracy.}
ATE RMSE [m] $\downarrow$ is reported after global alignment.
\textit{(Full-transform)} rows follow the SwiftVGGT protocol and are excluded from best/second-best highlighting.
For SwiftVGGT, our refinement is applied to the reproduced baseline.
}
\vspace{-0.5em}
\label{tab:vkitti}

\setlength{\tabcolsep}{3.0pt}
\renewcommand{\arraystretch}{1.0}
\scriptsize

\resizebox{\columnwidth}{!}{%
\begin{tabular}{l|rrrrr|r}
\toprule
\textbf{Method}
& \textbf{01}
& \textbf{02}
& \textbf{06}
& \textbf{18}
& \textbf{20}
& \textbf{Avg} \\
\midrule

VGGT-Long~\cite{vggtlong}
& \second{2.55} & \best{0.18} & \best{0.21}
& \second{0.74} & \second{3.54} & \second{1.444} \\

\textbf{VGGT-Long + Ours}
& \best{2.17} & \second{0.19} & \best{0.21}
& \best{0.49} & \best{1.87} & \best{0.984} \\

\midrule

SwiftVGGT~\cite{swiftvggt}
{\scriptsize\textit{(paper, full-transform)}}
& 1.291 & 0.686 & 0.416 & 1.509 & 7.361 & 2.253 \\

SwiftVGGT~\cite{swiftvggt}
{\scriptsize\textit{(reprod., full-transform)}}
& 3.697 & 0.709 & 0.337 & 1.035 & 4.002 & 1.956 \\

\textbf{SwiftVGGT + Ours}
{\scriptsize\textit{(full-transform)}}
& 3.206 & 0.721 & 0.326 & 1.154 & 4.238 & 1.929 \\

\bottomrule
\end{tabular}%
}
\vspace{-1.0em}
\end{table}
\vspace{-1.0em}
\paragraph{Implementation.}
For VGGT-Long, we use a chunk size of $L=60$ and an overlap size of $O=30$, while all other baseline hyperparameters follow the official configuration. For SwiftVGGT, we use the official dataset-specific configurations without modification. 
For BIRD, VGGT-Long uses the two overlap boundaries and center for $\mathcal{S}_{\mathrm{dir}}$, with the center position used for $\mathcal{S}_{\mathrm{mag}}$, while SwiftVGGT uses four evenly spaced direction positions and a single interior position for magnitude estimation. We set $\lambda=1.0$ for VGGT-Long and for SwiftVGGT on KITTI and Waymo, and $\lambda=0.5$ for SwiftVGGT on vKITTI~2. These settings are fixed across sequences.
% For \methodname, the position sets $\mathcal{S}_{\mathrm{dir}}$ and $\mathcal{S}_{\mathrm{mag}}$ are fixed per backbone and shared across all sequences. We use $|\mathcal{S}_{\mathrm{dir}}|=3$ and $|\mathcal{S}_{\mathrm{mag}}|=1$ for VGGT-Long, and $|\mathcal{S}_{\mathrm{dir}}|=4$ and $|\mathcal{S}_{\mathrm{mag}}|=1$ for SwiftVGGT. The update factor $\lambda$ is also fixed within each experimental setting and is not tuned per sequence. 
Per-frame alignments use the same registration procedure as $T_{\mathrm{full}}$, with a tighter robust threshold to account for the smaller number of correspondences at each position. All experiments are conducted on a single NVIDIA RTX 4090 GPU. Additional implementation details, per-condition vKITTI~2 results, runtime analysis, indoor-sequence evaluation, and reconstruction results are provided in the Appendix.
\subsection{Main results}
\label{sec:exp:main}
\begin{figure*}[t]
    \centering
    \includegraphics[width=0.8\textwidth]{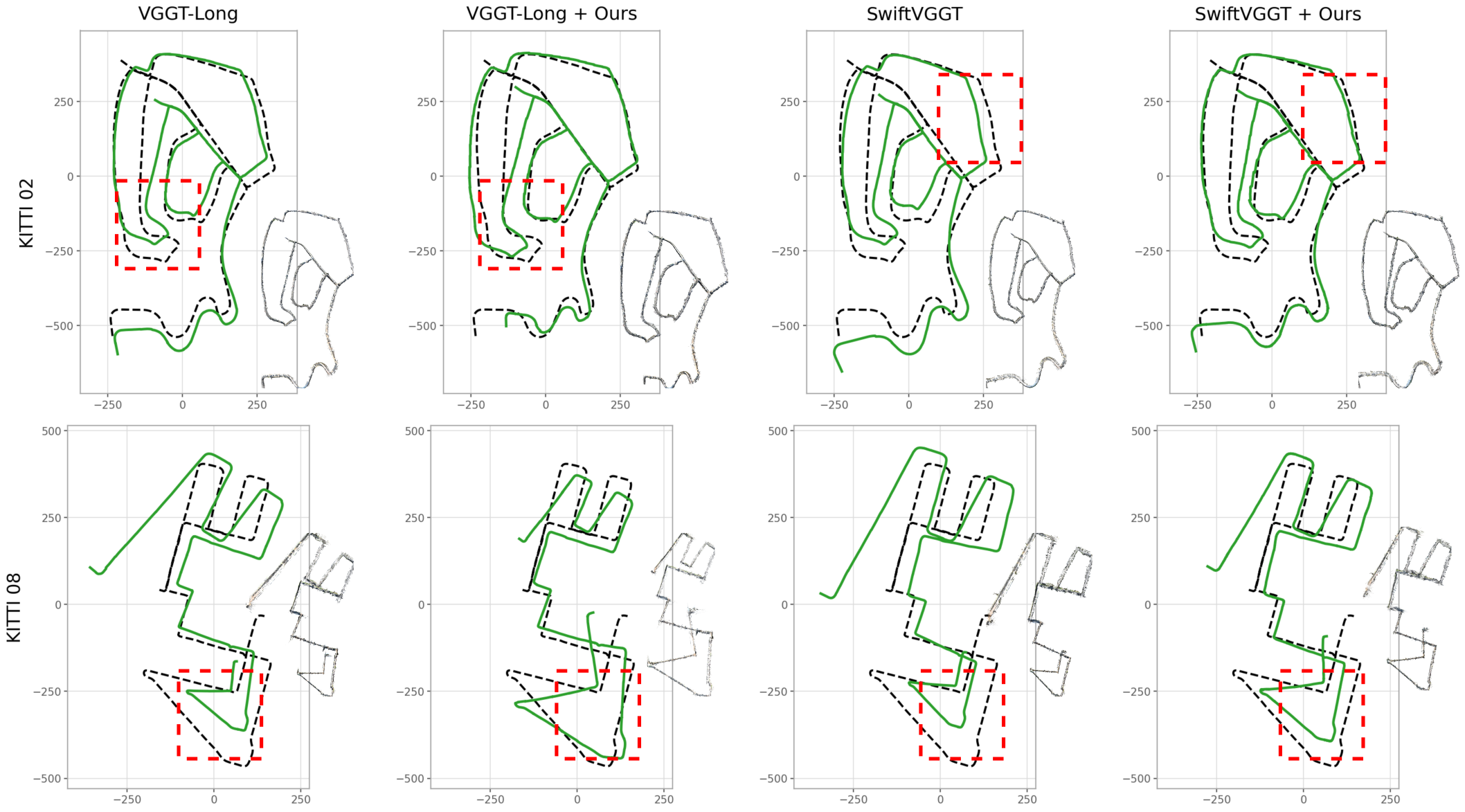}
    \caption{
\textbf{Trajectory and reconstruction visualization on KITTI Odometry.}
Results on sequences 02 and 08 after global alignment.
Highlighted regions show where \methodname~reduces trajectory drift and improves global reconstruction consistency.
}
    \vspace{-0.2cm}
    \label{fig:qualitative}
\end{figure*}
Tabs.~\ref{tab:kitti}--\ref{tab:vkitti} report the trajectory results on all three benchmarks.
BIRD consistently improves both VGGT-Long and SwiftVGGT across the evaluated datasets.
For VGGT-Long, the average ATE is reduced from $25.81$ to $20.98$\,m on KITTI ($18.7\%$), from $1.69$ to $1.48$\,m on Waymo ($12.4\%$), and from $1.444$ to $0.984$\,m on vKITTI~2 ($31.9\%$).
The refined VGGT-Long achieves the best average performance among the compared chunk-and-align pipelines on KITTI and Waymo, and the lowest overall average on vKITTI~2.

Larger improvements are observed on long KITTI sequences, where alignment errors accumulate over successive chunks.
For example, ATE is reduced from $74.3$ to $50.7$\,m on sequence 08 and from $27.8$ to $14.6$\,m on sequence 10.
In contrast, some low-error sequences exhibit regressions, consistent with the failure-case analysis in the Appendix.
BIRD also reduces SwiftVGGT ATE on KITTI by $9.7\%$, with smaller average improvements on Waymo and vKITTI~2, providing additional evidence that the refinement is not specific to VGGT-Long.

\subsection{Qualitative results}
\label{sec:exp:qualitative}

Fig.~\ref{fig:qualitative} presents qualitative comparisons on KITTI Odometry sequences 02 and 08, including the estimated trajectories and corresponding reconstructions.
The baseline exhibits accumulated trajectory drift and visible geometric inconsistencies, whereas the refined results remain better aligned with the ground truth and preserve more consistent global structure.
These qualitative results agree with the larger ATE improvements observed on long sequences.
\section{Ablation Study}
\label{sec:ablation}

We ablate the main design choices of BIRD on VGGT-Long, focusing on direction aggregation, frame-level decomposition, and the effect of point-level robust estimation.

\subsection{Sequence-level effect of direction aggregation}
\label{sec:ablation:chain}

Although per-pair directional differences between
direction sources appear small, wrong-direction updates
propagate along the sequence and can have a substantial
effect on global trajectory accuracy.

To quantify this effect, we fix the magnitude estimate
to the interior median $m^t_p$ across all variants so
that differences reflect only the choice of direction
set $\mathcal{S}_{\mathrm{dir}}$. For each chunk pair
$p$, let $\cos_p$ denote the cosine similarity between
the translation direction aggregated from
$\mathcal{S}_{\mathrm{dir}}$ and the translation
component of $\boldsymbol{\delta}_{\mathrm{GT}}$. We
define, for each sequence $s$,
\begin{equation}
D_{\mathrm{neg}}(s) = \sum_{p\in s}\mathbf{1}[\cos_p < 0]\, m^t_p\, |\cos_p|,
\label{eq:negative_projected_drift}
\end{equation}
the cumulative magnitude of translation updates
directed opposite to $\boldsymbol{\delta}_{\mathrm{GT}}$
along the sequence.

% tables/tab_ablation_negative_drift.tex
% Required in the preamble:
% \usepackage{adjustbox}

\begin{table}[t]
\centering
\caption{
\textbf{Effect of direction source on sequence-level drift.}
On KITTI Odometry with VGGT-Long, we ablate the overlap positions used
for direction aggregation.
All variants use the same interior magnitude estimate and differ only
in the choice of $\mathcal{S}_{\mathrm{dir}}$.
Mean cosine and negative-cosine pairs are computed between the estimated
and ground-truth residual directions.
$D_{\mathrm{neg}}$ measures the sequence-level contribution of negatively
oriented chunk pairs, averaged over 11 KITTI sequences.
}
\label{tab:negative_projected_drift}

\setlength{\tabcolsep}{4pt}
\renewcommand{\arraystretch}{1.05}
\small

\begin{adjustbox}{max width=\columnwidth}
\begin{tabular}{lccc}
\toprule
Direction source
& \shortstack{Mean cosine\\$\uparrow$}
& \shortstack{Negative-cosine\\pairs $\downarrow$}
& \shortstack{$D_{\mathrm{neg}}$ [m]\\$\downarrow$} \\
\midrule
Interior only
& $0.15$
& $32.6\%$
& $6.79$ \\
Boundary only
& $0.20$
& $32.0\%$
& $11.16$ \\
$B \cup I$ consensus
& \best{0.21}
& \best{29.9\%}
& \best{6.09} \\
\bottomrule
\end{tabular}
\end{adjustbox}
\vspace{-1.0em}
\end{table}

As shown in Tab.~\ref{tab:negative_projected_drift},
boundary-only direction achieves a higher mean cosine
than interior-only, $0.20$ against $0.15$, consistent
with the directional analysis in Sec.~\ref{sec:analysis}.
However, boundary-only produces a substantially larger
$D_{\mathrm{neg}}$ of $11.16$\,m against $6.79$\,m, even
though the fraction of negative-cosine pairs is similar
at $32.0\%$ and $32.6\%$. 
% When a boundary direction
% update points opposite to $\boldsymbol{\delta}_{\mathrm{GT}}$,
% the full interior magnitude estimate is still applied in
% that wrong direction, and this contribution accumulates
% along the sequence. 
When an estimated direction points opposite to $\boldsymbol{\delta}_{\mathrm{GT}}$,
the same interior magnitude estimate still scales the update, producing a wrong-direction projected component $m^t_p|\cos_p|$ that accumulates along the sequence.
% The $B\cup I$ combined region reduces
% the fraction of negative-cosine pairs to $29.9\%$ and
% lowers the magnitude of wrong-direction contributions by
% aggregating directions across overlap positions, yielding
% the smallest $D_{\mathrm{neg}}$ at $6.09$\,m. 
The $B\cup I$ direction consensus reduces the fraction of negative-cosine pairs to $29.9\%$ and yields the smallest $D_{\mathrm{neg}}$ at $6.09$\,m.
The benefit
of combining boundary and interior positions therefore
becomes more evident at the sequence level, where
wrong-direction updates accumulate over successive chunks.
% As shown in Tab.~\ref{tab:negative_projected_drift},
% boundary-only direction achieves a higher mean cosine
% than interior-only ($0.20$ vs $0.15$), consistent with
% the directional analysis in Sec.~\ref{sec:analysis}.
% However, boundary-only produces a substantially larger
% $D_{\mathrm{neg}}$ ($11.16$ vs $6.79$\,m), despite a
% similar fraction of negative-cosine pairs ($32.0\%$ vs
% $32.6\%$). When a boundary direction update points
% opposite to $\boldsymbol{\delta}_{\mathrm{GT}}$, the
% full interior magnitude estimate is still applied in
% that wrong direction, and this contribution accumulates
% along the sequence. The $B\cup I$ combined region
% reduces both the fraction of negative-cosine pairs to
% $29.9\%$ and the magnitude of wrong-direction
% contributions by averaging across overlap positions,
% yielding the smallest $D_{\mathrm{neg}}$ ($6.09$\,m).
% The benefit of including boundary positions in
% direction aggregation is therefore not visible at the
% per-pair level, but emerges at the sequence level
% through reduced accumulation of wrong-direction
% updates.

\subsection{Joint-solve vs. frame-level aggregation}
\label{sec:ablation:fusion_rules}

We compare variants that incorporate the boundary--interior asymmetry at different levels. \emph{Joint-solve} variants keep the
single $\mathrm{Sim}(3)$ fit over all overlap frames
and adjust per-correspondence weights or exclude
boundary correspondences.
\emph{Frame-level} variants instead decompose the
overlap into per-frame alignments and aggregate
their residuals, as in the proposed method.
Tab.~\ref{tab:ablation_direction_magnitude} reports the results.
% Required in the preamble:
% \usepackage{adjustbox}

\begin{table}[t]
\centering
\caption{
\textbf{Ablation of boundary--interior fusion on VGGT-Long.}
ATE RMSE [m] $\downarrow$ is reported on KITTI Odometry and Virtual KITTI~2.
\emph{Joint-solve} variants modify a single $\mathrm{Sim}(3)$ fit, while \emph{frame-level} variants aggregate per-position alignments.
KITTI* excludes sequence 01, and $B$/$I$ denote boundary/interior positions.
}
\label{tab:ablation_direction_magnitude}

\small
\setlength{\tabcolsep}{3pt}
\renewcommand{\arraystretch}{1.0}

\begin{adjustbox}{max width=\columnwidth}
\begin{tabular}{llll|cc}
\toprule
Variant
& Level
& Direction
& Magnitude
& KITTI*
& vKITTI \\
\midrule

$T_{\mathrm{full}}$
& joint
& all
& all
& 22.68
& 1.486 \\

Position-weighted joint
& joint
& $w_r{=}0.5$ on $B$
& $w_r{=}0.5$ on $B$
& 21.49
& 1.263 \\

Interior-only joint
& joint
& $I$
& $I$
& 19.82
& 1.124 \\

\midrule

Center only
& frame
& center
& center
& 18.21
& \underline{1.144} \\

Naive residual median
& frame
& all
& all
& 18.36
& 1.301 \\

\textbf{Ours}
& frame
& $B \cup I$
& $I$
& \textbf{17.95}
& \textbf{0.984} \\

\bottomrule
\end{tabular}
\end{adjustbox}
\vspace{-1.0em}
\end{table}
\vspace{-1.0em}
\paragraph{Joint-solve baselines.}
Two natural ways to apply the boundary-interior asymmetry
without departing from the single-$\mathrm{Sim}(3)$
formulation are (i) down-weighting boundary correspondences
($w_r{=}0.5$ on boundary, $w_r{=}1.0$ on interior), and
(ii) excluding boundary correspondences entirely. As shown
in Tab.~\ref{tab:ablation_direction_magnitude}, both improve
over $T_{\mathrm{full}}$. KITTI Avg* is reduced from $22.68$
to $21.49$\,m and vKITTI Avg from $1.486$ to $1.263$\,m by
the position-weighted joint, and these are reduced further
to $19.82$\,m and $1.124$\,m by the interior-only joint. These improvements are consistent with the boundary magnitude overestimation observed in Sec.~\ref{sec:analysis}.
However, a joint solve cannot separately exploit the directional information retained at boundary positions while relying on interior positions for magnitude estimation.
\vspace{-1.0em}
\paragraph{Frame-level decomposition.}
Both joint-solve baselines underperform \methodname~on both datasets.
% Notably, the simplest frame-level variant, using only the center single-frame alignment, already reaches $18.21$ / $1.144$\,m, outperforming the strongest tested joint-solve variant on KITTI and achieving comparable performance on vKITTI~2.
Notably, the simplest frame-level variant, using only the center single-frame alignment, already reaches $18.21$ / $1.144$\,m, outperforming the strongest tested joint-solve variant on KITTI and achieving comparable performance on vKITTI~2.
This result shows that frame-level decomposition can be competitive with or outperform the tested joint-solve strategies even before direction--magnitude separation is introduced.
% This result shows that decomposing the overlap into per-position alignments provides substantial gains beyond the tested correspondence-level weighting strategies.
\vspace{-1.0em}
\paragraph{Direction--magnitude separation.}
Within the frame-level variants, the proposed direction--magnitude separation achieves the best performance on both datasets.
Compared with center-only, \methodname~reduces vKITTI~2 Avg from $1.144$ to $0.984$\,m ($14.0\%$) and KITTI Avg* from $18.21$ to $17.95$\,m.
The naive residual median is also frame-level but aggregates direction and magnitude from the same positions, resulting in $18.36$ / $1.301$\,m.
These results support separating direction aggregation from interior-based magnitude estimation, consistent with the analysis in Sec.~\ref{sec:analysis}.
\begin{table}[t]
\centering
\caption{
\textbf{Comparison with robust $\mathrm{Sim}(3)$ estimators.}
ATE RMSE [m] $\downarrow$ is reported on KITTI Odometry.
All variants use the same full-overlap correspondences.
KITTI Avg* excludes sequence 01.
}
\vspace{-0.15cm}
\label{tab:ablation_robust_sim3}

\setlength{\tabcolsep}{5.0pt}
\renewcommand{\arraystretch}{0.9}
\small

\begin{adjustbox}{max width=\columnwidth}
\begin{tabular}{l|l|rr}
\toprule
Method & Setting & KITTI Avg & KITTI Avg* \\
\midrule
$T_{\mathrm{full}}$
& ---
& $25.81$
& $22.68$ \\
\midrule
Huber loose
& $\delta{=}0.1$, $i{=}5$
& $25.70$
& $22.44$ \\
\midrule
Huber tight
& $\delta{=}0.001$, $i{=}20$
& $25.70$
& $24.30$ \\
Huber tight
& $\delta{=}0.01$, $i{=}20$
& $24.95$
& $23.54$ \\
Huber tight
& $\delta{=}0.03$, $i{=}20$
& $24.31$
& $22.97$ \\
Cauchy
& $c{=}0.03$, $i{=}20$
& $33.06$
& $23.76$ \\
MAGSAC++
& $\sigma{=}0.03$, $i{=}20$
& $35.32$
& $23.54$ \\
\midrule
\textbf{Ours}
& direction--magnitude split
& $\mathbf{20.98}$
& $\mathbf{17.95}$ \\
\bottomrule
\end{tabular}
\end{adjustbox}
\vspace{-0.25cm}
\end{table}
\subsection{Comparison with robust \texorpdfstring{$\mathrm{Sim}(3)$}{Sim(3)} estimators}
\label{sec:ablation:robust_sim3}

We further compare against robust $\mathrm{Sim}(3)$ estimators that reduce the contribution of high-residual correspondences within the same joint solve.
Huber~\cite{huber} and Cauchy~\cite{barron2019general} losses vary the influence function through the choice of loss and scale parameter, while MAGSAC++~\cite{magsacpp} adaptively estimates the inlier threshold.
All variants use the same correspondences as $T_{\mathrm{full}}$.

As shown in Tab.~\ref{tab:ablation_robust_sim3}, changing the point-level robust estimator gives little improvement over $T_{\mathrm{full}}$. The tested Huber variants provide no consistent improvement over the baseline, and the tighter settings with $i{=}20$ progressively worsen Avg* as $\delta$ decreases from $0.03$ to $0.001$.
Cauchy and MAGSAC++~\cite{magsacpp} also degrade the result, reaching Avg* of $23.76$\,m and $23.54$\,m respectively.
The best robust variant reaches only $22.44$\,m on Avg* (Huber, $\delta{=}0.1$), still above the simplest position-aware joint baseline at $21.49$\,m and substantially above the proposed refinement at $17.95$\,m.
These results show that the gain from the proposed refinement is not reproduced by the tested point-level robust estimators within a joint $\mathrm{Sim}(3)$ solve. Instead, they support frame-level decomposition of the overlap as the more effective direction for improving alignment.
\section{Conclusion}
We analyzed how individual overlap positions contribute to chunk alignment in long-sequence 3D reconstruction. Our analysis reveals a consistent position-dependent structure in which residual directions remain informative across the overlap, while reliable magnitude estimates are concentrated in interior positions. Based on this observation, we proposed \methodname, a lightweight refinement module that combines directional cues across the overlap with magnitude estimates from interior positions to refine the full-overlap alignment without additional feed-forward inference. \methodname consistently improves trajectory accuracy on VGGT-Long and SwiftVGGT across KITTI, Waymo, and vKITTI~2.
However, when the baseline alignment error is already small, the residual may contain limited correction signal, and the fixed update factor $\lambda$ may slightly perturb an otherwise stable alignment.
Developing adaptive refinement strategies and extending the position-dependent analysis to broader long-sequence reconstruction paradigms remain promising directions for future work.

% -------------------------------------------------------------------------
% References
% -------------------------------------------------------------------------

% WARNING: do not include supplementary pages in the main submission PDF.
% =====================================================================
% Supplementary Material
% Position Matters in the Overlap: Analyzing Chunk Alignment for Long RGB Sequences
%
% Include this file after the main-paper bibliography, following the
% official 3DV supplementary-material structure.
% =====================================================================
\clearpage
% NOTE: \setcounter{page}{1} is commented out so that the supplementary pages
% continue the main-paper numbering. With the counter reset, the pagebackref
% entries in the bibliography (e.g. "2, 3, 5, 6, 4") mix main-paper and
% supplementary page numbers and cannot be disambiguated. Re-enable the line
% below only if the supplementary is compiled as a standalone PDF.
% \setcounter{page}{1}
\maketitlesupplementary

\section{Additional Analysis of the Boundary--Interior Structure}
\label{sec:supp_structure}

\subsection{Origin of the Boundary--Interior Contrast}
\label{sec:supp_origin}

Sec.~\ref{sec:analysis:structure} of the main paper shows that alignment residuals vary systematically
with position within the overlap, with larger residual magnitudes near the
boundaries and smaller ones in the interior. Here, we further analyze the
factors underlying this boundary--interior contrast. In particular, we
investigate whether the asymmetric temporal context near chunk boundaries
contributes to the increased boundary residuals, and whether this behavior is
also observed with a different reconstruction backbone.
\vspace{-1.0em}
\begin{table}[t]
\centering
\small
% \caption{\textbf{Boundary--interior residual ratios under asymmetric temporal context.}
% $L/I$ and $R/I$ denote the ratios of the mean translation residual magnitude
% over the leftmost and rightmost six overlap positions, respectively, to that
% over the central six positions. Bold indicates the boundary on the side with
% missing temporal context.}
\caption{\textbf{Boundary--interior error ratios under asymmetric temporal context.}
L/I and R/I denote the ratios of the mean chunk-specific translation error
magnitude over the leftmost and rightmost six overlap positions, respectively,
to that over the central six positions. Bold indicates the boundary on the
side with missing temporal context.}
\label{tab:supp_context}
\begin{tabular}{lcccc}
\toprule
& \multicolumn{2}{c}{VGGT} & \multicolumn{2}{c}{$\pi^3$~\cite{pi3}} \\
\cmidrule(lr){2-3}\cmidrule(lr){4-5}
Prediction & $L/I$ & $R/I$ & $L/I$ & $R/I$ \\
\midrule
$\mathcal{C}_k$     & 1.28 & $\mathbf{2.29}$ & 1.42 & $\mathbf{2.25}$ \\
$\mathcal{C}_{k+1}$ & $\mathbf{2.97}$ & 1.65 & $\mathbf{2.52}$ & 1.55 \\
\bottomrule
\end{tabular}
\end{table}

\paragraph{Missing-side context hypothesis.}
As discussed in the main paper and prior work, the geometry predicted for the
same frame can vary depending on the temporal context in which it is
processed. Motivated by this observation, we hypothesize that the asymmetric
temporal context near chunk boundaries contributes to the larger alignment
residuals observed at the overlap boundaries.

To test this hypothesis, we use the fact that the same overlap appears at
different locations in two adjacent chunks. For neighboring chunks
$\mathcal{C}_k$ and $\mathcal{C}_{k+1}$ sharing the same overlap, the overlap
is located at the right end of $\mathcal{C}_k$ and at the left end of
$\mathcal{C}_{k+1}$. Consequently, the same overlap frames are processed under
different temporal contexts. In $\mathcal{C}_k$, observations beyond the
right chunk boundary are unavailable, whereas in $\mathcal{C}_{k+1}$,
observations beyond the left chunk boundary are unavailable. In contrast,
interior overlap positions have temporal context available on both sides.
% Under this hypothesis, the right boundary is expected to exhibit larger
% residuals in $\mathcal{C}_k$, whereas the left boundary is expected to exhibit
% larger residuals in $\mathcal{C}_{k+1}$.
Under this hypothesis, the right boundary is expected to exhibit larger
chunk-specific errors in $\mathcal{C}_k$, whereas the left boundary is expected
to exhibit larger chunk-specific errors in $\mathcal{C}_{k+1}$.

\paragraph{Chunk-specific error analysis.}
The residual $\delta_r$ in Eq.~\ref{eq:delta} is defined between a pair of
adjacent chunks and therefore cannot be attributed to either chunk
individually. To isolate the prediction error associated with each chunk, we
instead align the predicted camera centers of each chunk independently to the
ground-truth trajectory using a Sim(3) Umeyama alignment over the full chunk.
We then measure the per-position translation error
$e(r)=\hat{\mathbf{c}}(r)-\mathbf{c}_{\mathrm{GT}}(r)$ at the shared overlap
frames separately for $\mathcal{C}_k$ and $\mathcal{C}_{k+1}$. The evaluated
overlap frames are identical in the two chunks, while their predicted geometry
is obtained under different temporal contexts. This analysis is conducted on
KITTI Odometry with $L=75$ and $O=30$.

To quantify this boundary--interior difference, we compute the mean
translation error magnitude over the leftmost six, central six, and rightmost
six overlap positions. We define L/I and R/I as the ratios of the left and
right boundary errors, respectively, to the interior error. Values greater
than one indicate larger errors at the corresponding boundary than in the
overlap interior.

As shown in Table~\ref{tab:supp_context}, the observed asymmetry follows this
prediction. In $\mathcal{C}_k$, the right boundary exhibits the larger error,
while in $\mathcal{C}_{k+1}$, the left boundary exhibits the larger error.
The same pattern is observed for both VGGT and $\pi^3$~\cite{pi3}. These
results are consistent with asymmetric temporal context contributing to the
boundary--interior contrast.

\paragraph{Controlled context intervention.}
We further examine the role of asymmetric temporal context by selectively
providing additional context to the two adjacent chunks. Starting from the
original chunk pair, we append $P=15$ real neighboring frames to
$\mathcal{C}_k$, extending it beyond its right boundary. This provides
additional future context to the overlap positions near the right boundary of
$\mathcal{C}_k$, where temporal context is limited. For comparison, we append
the same number of frames to the right side of $\mathcal{C}_{k+1}$, where
future context is already available to the shared overlap. The same overlap
frames are used to compute the errors in all conditions.

Table~\ref{tab:supp_context_intervention} reports the percentage change in the
median boundary translation error relative to the original chunk pair.
\begin{table}[t]
\centering
\small
\caption{\textbf{Controlled intervention on asymmetric temporal context.}
Percentage change in the median boundary translation error relative to the
original chunk pair. We append $P=15$ real neighboring frames either beyond
the boundary with limited temporal context or on the side where temporal
context is already available. Negative values indicate reduced errors.}
\label{tab:supp_context_intervention}
\begin{tabular}{lcc}
\toprule
Backbone & Limited-context side & Opposite side \\
\midrule
VGGT     & $\mathbf{-13\%}$ & $+1\%$ \\
$\pi^3$  & $\mathbf{-30\%}$ & $-5\%$ \\
\bottomrule
\end{tabular}
\end{table}
Providing additional context beyond the limited-context boundary reduces the
median boundary translation error by $13\%$ for VGGT and $30\%$ for
$\pi^3$~\cite{pi3}. In contrast, adding the same number of frames on the opposite side
results in only minor changes of $+1\%$ and $-5\%$, respectively. The
substantially larger reduction on the limited-context side indicates that the
effect cannot be explained by adding neighboring frames alone, and is
consistent with asymmetric temporal context contributing to the
boundary--interior contrast.

\paragraph{Evaluation on a different backbone.}
We further evaluate BIRD on a $\pi^3$-based long-sequence chunk-and-align
pipeline without modifying the backbone itself. On KITTI, the average ATE
decreases from $29.88$~m to $28.59$~m, with improvements on 8 of 11
sequences. Together with the preceding positional analysis, these results show
that the boundary--interior pattern is not limited to VGGT and that the
corresponding BIRD refinement can also be applied to a different feed-forward
reconstruction backbone.

\subsection{Robustness to the Partition Definition}
\label{sec:supp_partition}

Sec.~\ref{sec:analysis:structure} of the main paper defines the boundary region $B$ using the first and
last $O/5$ overlap positions and the interior region $I$ using the central
$O/5$ positions. Here, we examine whether the boundary--interior contrast
remains consistent under different partition choices.

We parameterize the partition using $b$ positions at each boundary, $i$
positions at the center, and a gap of $g$ positions on each side, such that
$2b+2g+i=O=30$. With $i=6$ fixed, we vary
$b\in\{3,\ldots,12\}$ and adjust $g$ accordingly. We additionally evaluate
the no-gap setting $(b,g,i)=(10,0,10)$.

For each chunk pair $p$, we compute the difference between the mean boundary
and interior translation residual magnitudes,
\[
d_p=B^{\mathrm{mean}}_p-I^{\mathrm{mean}}_p,
\]
and report the median across chunk pairs. As shown in
Table~\ref{tab:supp_partition}, this difference remains positive for all
tested partitions on both KITTI and vKITTI 2. This shows that the larger
boundary residuals are consistently observed across different choices of
$B$ and $I$.

\begin{table}[t]
\centering
\scriptsize
\setlength{\tabcolsep}{3.5pt}
\caption{\textbf{Partition sensitivity on the translation component.}
Each cell reports the paired median
$\tilde{\Delta}=B^{\mathrm{mean}}-I^{\mathrm{mean}}$ (cm).
All entries satisfy Wilcoxon signed-rank $p<10^{-3}$.
The main-paper default is shown in bold.}
\label{tab:supp_partition}
\begin{tabular}{cccrr}
\toprule
$b$ & $g$ & $i$ & KITTI & vKITTI 2 \\
\midrule
3  & 9 & 6 & $+0.754$ & $+0.099$ \\
4  & 8 & 6 & $+0.690$ & $+0.099$ \\
5  & 7 & 6 & $+0.653$ & $+0.093$ \\
\textbf{6} & \textbf{6} & \textbf{6} &
$\mathbf{+0.588}$ & $\mathbf{+0.081}$ \\
7  & 5 & 6 & $+0.548$ & $+0.086$ \\
8  & 4 & 6 & $+0.527$ & $+0.075$ \\
9  & 3 & 6 & $+0.499$ & $+0.067$ \\
10 & 2 & 6 & $+0.487$ & $+0.064$ \\
11 & 1 & 6 & $+0.456$ & $+0.060$ \\
12 & 0 & 6 & $+0.427$ & $+0.057$ \\
\midrule
10 & 0 & 10 & $+0.438$ & $+0.059$ \\
\bottomrule
\end{tabular}
\end{table}

\begin{figure}[t]
\centering
\includegraphics[width=\linewidth]{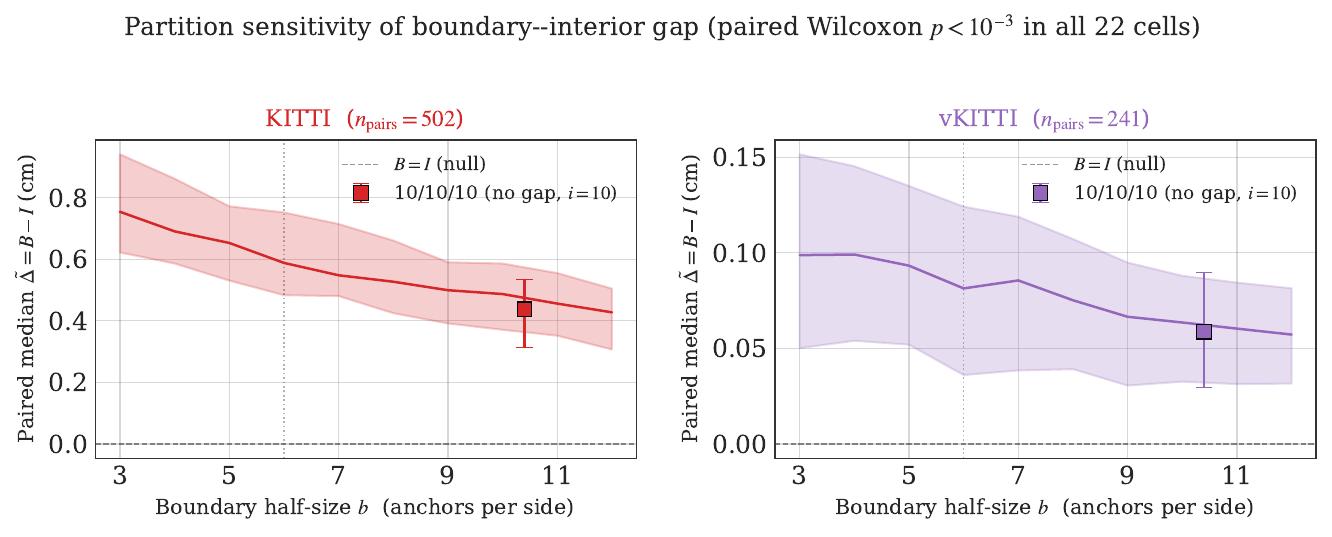}
\caption{\textbf{Partition sensitivity curves on KITTI Odometry and Virtual
KITTI 2.} The boundary--interior gap remains positive across all tested
partition choices and gradually decreases as the boundary region expands
toward the overlap interior.}
\label{fig:supp_partition}
\end{figure}

Figure~\ref{fig:supp_partition} visualizes the same trend across partition
choices. As the boundary region expands toward the overlap interior, the
boundary--interior gap gradually decreases while remaining positive throughout
the tested range. The boundary--interior contrast is therefore preserved
across different partition definitions.

\paragraph{Direction--magnitude decomposition across partitions.}
We further examine whether the directional and magnitude characteristics used
by BIRD remain consistent across different partition choices.
Table~\ref{tab:supp_partition_decomp} compares the directional agreement and
magnitude ratio of the boundary and interior residuals on KITTI.

Across all tested partitions, both boundary and interior residuals maintain
positive cosine similarity with the correction direction. Thus, the
directional cues remain consistent as the definitions of $B$ and $I$ vary.
% For magnitude, $\rho(B)$ remains larger than $\rho(I)$ across all settings,
For magnitude, $\eta_B$ remains larger than $\eta_I$ across all settings,
showing that the relatively larger boundary residual magnitudes are also
preserved under different partition choices.

\begin{table*}[t]
\centering
\small
\setlength{\tabcolsep}{4pt}
\caption{\textbf{Robustness of the direction--magnitude decomposition to
partition choice on KITTI.}
Direction and magnitude statistics remain consistent across representative boundary--interior partitions. Regional statistics are averaged across chunk pairs, while $\tilde{\Delta}$ denotes the median of the paired boundary--interior differences. The main-paper default is shown in bold.}
\label{tab:supp_partition_decomp}

\begin{tabular}{ccc|cccc|cccc}
\toprule
& & 
&
\multicolumn{4}{c|}{Direction cosine} &
\multicolumn{4}{c}{Magnitude ratio $\eta$} \\
\cmidrule(lr){4-7}\cmidrule(lr){8-11}
$b$ & $g$ & $i$
& $\cos(B)$ & $\cos(I)$ & $\tilde{\Delta}$ & $p$
& $\eta_B$ & $\eta_I$ & $\tilde{\Delta}$ & $p$ \\
% & \multicolumn{4}{c}{Direction cosine} & 
% \multicolumn{4}{c}{Magnitude ratio $\eta$} \\
% $b$ & $g$ & $i$ & $\cos(B)$ & $\cos(I)$ & $\Delta$ & $p$ &
% $\eta_B$ & $\eta_I$ & $\Delta$ & $p$ \\

\midrule
3  & 9 & 6 & +0.263 & +0.222 & +0.033 & 0.067
           & 2.150 & 1.816 & +0.280 & $<10^{-21}$ \\
4  & 8 & 6 & +0.266 & +0.222 & +0.029 & 0.052
           & 2.116 & 1.816 & +0.257 & $<10^{-20}$ \\
5  & 7 & 6 & +0.265 & +0.222 & +0.018 & 0.056
           & 2.084 & 1.816 & +0.242 & $<10^{-19}$ \\
\textbf{6} & \textbf{6} & \textbf{6}
           & \textbf{+0.264} & \textbf{+0.222}
           & \textbf{+0.030} & \textbf{0.038}
           & \textbf{2.061} & \textbf{1.816}
           & \textbf{+0.219} & \textbf{$<10^{-18}$} \\
8  & 4 & 6 & +0.265 & +0.222 & +0.038 & 0.024
           & 2.024 & 1.816 & +0.186 & $<10^{-17}$ \\
10 & 2 & 6 & +0.267 & +0.222 & +0.026 & 0.014
           & 1.994 & 1.816 & +0.166 & $<10^{-16}$ \\
\bottomrule
\end{tabular}
\end{table*}

% The magnitude ratio is defined as
% $\rho_R=|R|^{-1}\sum_{r\in R}
% \lVert\mathbf{t}_r\rVert/\lVert\mathbf{t}_{\mathrm{GT}}\rVert$,
% following Eq.~(5) of the main paper. This quantity is evaluated separately within each region of a given chunk pair.
% The table reports the mean across chunk pairs, while Tab.~1 of the main paper reports the median of the same per-pair quantities for both the direction cosine and the magnitude ratio.
% Due to the heavy-tailed nature of these distributions, the mean values are consistently higher than the corresponding medians. For example, the KITTI boundary magnitude ratio is $2.061$ when averaged and $1.432$ when reported as a median. Importantly, the relative ordering between the boundary and interior regions remains unchanged.
% Here, $\tilde{\Delta}$ denotes the median of the paired boundary--interior differences, and $p$ denotes the $p$-value obtained from the Wilcoxon signed-rank test.
% The magnitude ratio is defined as
% $\rho_R=|R|^{-1}\sum_{r\in R}
% \lVert\mathbf{t}_r\rVert/\lVert\mathbf{t}_{\mathrm{GT}}\rVert$,
% following Eq.~(5) of the main paper. This quantity is evaluated separately
% within each region of a given chunk pair. The table reports the mean across
% chunk pairs, while Table~\ref{tab:region_analysis} of the main paper reports the median of the same
% per-pair quantities for both the direction cosine and the magnitude ratio.
% Here, $\tilde{\Delta}$ denotes the median of the paired boundary--interior
% differences, and $p$ denotes the $p$-value obtained from the Wilcoxon
% signed-rank test.
The magnitude ratio follows Eq.~\ref{eq:eta} of the main paper and is computed
separately within each region of each chunk pair. The regional columns report
means across chunk pairs, while $\tilde{\Delta}$ denotes the median of the
paired boundary--interior differences and $p$ is obtained from the Wilcoxon
signed-rank test.

Overall, both the boundary--interior residual magnitude gap and the
direction--magnitude characteristics remain consistent across the tested
partition choices. This indicates that the default partition used in the main
analysis captures positional residual characteristics that persist under
different definitions of the boundary and interior regions.
% =====================================================================
\section{Sensitivity to the Damping Factor $\lambda$}
\label{sec:supp_sensitivity}

The update factor $\lambda$ controls the strength of the refinement.
Setting $\lambda=0$ recovers $T_{\mathrm{full}}$, while $\lambda=1$ applies
the full estimated correction. Table~\ref{tab:supp_damping} reports the
sensitivity of VGGT-Long to different values of $\lambda$. For Virtual KITTI
2, this diagnostic sweep uses the Clone condition from each of the five
evaluated scenes rather than the 30 condition average reported in Table~\ref{tab:vkitti} of the main paper.

\begin{table}[t]
\centering
\small
\setlength{\tabcolsep}{3.2pt}
\caption{\textbf{Sensitivity to the damping factor $\lambda$.}
ATE RMSE [m] $\downarrow$ with VGGT-Long. Avg* excludes KITTI sequence 01.
The vKITTI 2 sweep uses the Clone condition of the five evaluated scenes.}
\label{tab:supp_damping}
\resizebox{\linewidth}{!}{%
\begin{tabular}{lccccc}
\toprule
Dataset & $\lambda=0$ & $0.25$ & $0.5$ & $0.75$ & $1.0$ \\
\midrule
KITTI (11 seq), Avg    & 25.81 & 23.70 & 22.08 & 21.10 & \textbf{20.98} \\
\quad Avg* (excl.\ 01) & 22.68 & 20.52 & 18.89 & \textbf{17.95} & \textbf{17.95} \\
Waymo (9 seg)          & 1.693 & 1.630 & 1.573 & 1.523 & \textbf{1.483} \\
vKITTI 2 (Clone, 5 scenes)
                       & 1.353 & 1.166 & 1.005 & 0.899 & \textbf{0.894} \\
\bottomrule
\end{tabular}%
}
\vspace{-2.0em}
\end{table}

% Across datasets, performance improves monotonically or nearly monotonically as
% $\lambda$ increases. On KITTI, the best overall average is obtained at
% $\lambda=1$, while the average excluding sequence 01 is identical at
% $\lambda=0.75$ and $\lambda=1$. Waymo and vKITTI 2 show a similar trend, with
% the best performance obtained near the upper end of the sweep.

% At the sequence level, the preferred correction strength
% can vary. Sequences with larger drift tend to benefit from stronger
% corrections, while already accurate sequences may reach their best performance
% at an intermediate value of $\lambda$ or show a small degradation as
% $\lambda$ increases.
% Across all three datasets, ATE decreases monotonically or remains unchanged
% as $\lambda$ increases over the tested range. This indicates that the full
% correction used by VGGT-Long is not sensitive to moderate reductions in the
% update strength.
Across all three datasets, ATE decreases monotonically or remains unchanged
as $\lambda$ increases over the tested range. Performance at $\lambda=0.75$
is already close to that at $\lambda=1$, indicating that the improvement is
not tied to a narrowly tuned update strength.
\section{Additional Evaluation}
\label{sec:supp_additional_eval}

\subsection{Comparison with Classical and Streaming SLAM}
\label{sec:supp_slam}

% Sec.~6.1 of the main paper focuses the comparison on recent feed-forward
% chunk-and-align pipelines. Here, we additionally compare against established
% SLAM systems, including classical methods such as DPV-SLAM~\cite{dpvslam} and
% DROID-SLAM~\cite{droidslam}, as well as recent streaming feed-forward methods
% such as MASt3R-SLAM~\cite{mast3rslam} and CUT3R~\cite{cut3r}.
Sec.~\ref{sec:exp:setup} of the main paper focuses the comparison on recent
feed-forward chunk-and-align pipelines. Here, we additionally compare against
established SLAM systems, including calibrated learning-based SLAM methods such as
DPV-SLAM~\cite{dpvslam} and DROID-SLAM~\cite{droidslam}, as well as recent streaming
feed-forward methods such as MASt3R-SLAM~\cite{mast3rslam} and CUT3R~\cite{cut3r}.
Results on KITTI Odometry and the Waymo Open Dataset are reported in
Tables~\ref{tab:supp_slam_kitti} and~\ref{tab:supp_slam_waymo}, respectively.
These methods differ in camera calibration requirements, reconstruction
density, and failure modes. We therefore use these results to provide a broader
comparison across long-sequence reconstruction systems rather than a strictly
controlled ranking.

On KITTI, Table~\ref{tab:supp_slam_kitti} shows that VGGT-Long + Ours achieves
an average ATE of $20.98$~m, compared with $53.03$~m for DPV-SLAM and
$100.28$~m for DROID-SLAM, both of which use camera calibration.
Several streaming feed-forward methods encounter difficulties on the full
KITTI sequences. MASt3R-SLAM loses tracking, while Fast3R and FastVGGT run out
of memory on all sequences. CUT3R completes only sequences 03 and 04, the two
shortest sequences in the benchmark, and runs out of memory on the remaining
nine, so no average is reported. In contrast, the chunk-and-align pipelines
process the complete sequences, and BIRD reduces the average ATE of VGGT-Long
from $25.81$~m to $20.98$~m.
% On KITTI, Table~\ref{tab:supp_slam_kitti} shows that VGGT-Long + Ours achieves
% an average ATE of $20.98$~m, compared with $53.03$~m for DPV-SLAM and
% $100.28$~m for DROID-SLAM, both of which use camera calibration. 
% % Several
% % streaming feed-forward methods encounter difficulties on the full KITTI
% % sequences. 
% % MASt3R-SLAM loses tracking, while CUT3R, Fast3R, and FastVGGT run
% % out of memory. 
% Several streaming feed-forward methods encounter difficulties on the full
% KITTI sequences. MASt3R-SLAM loses tracking, and Fast3R and FastVGGT run out of
% memory on all sequences. CUT3R completes only sequences 03 and 04, the two shortest
% sequences in the benchmark, and runs out of memory on the remaining nine, so no
% average is reported.
% In contrast, the chunk-and-align pipelines process the complete
% sequences, and BIRD reduces the average ATE of VGGT-Long from $25.81$~m to
% $20.98$~m.

A similar trend is observed on Waymo. As shown in
Table~\ref{tab:supp_slam_waymo}, VGGT-Long + Ours achieves an average ATE of
$1.48$~m, the lowest among the methods reported in the table. The corresponding
averages are $4.31$~m for DROID-SLAM, $4.89$~m for MASt3R-SLAM, and
$9.75$~m for CUT3R. BIRD also improves the VGGT-Long baseline from
$1.69$~m to $1.48$~m.

Overall, these results provide broader context for the performance and
scalability of different long-sequence reconstruction systems. Within the
chunk-and-align setting, BIRD reduces the average ATE of the underlying
VGGT-Long baseline while retaining the same reconstruction and evaluation
pipeline. It reuses the existing overlap predictions and requires no
additional feed-forward inference.
% Overall, feed-forward chunk-and-align pipelines achieve comparable trajectory
% accuracy to established SLAM and streaming methods on long driving sequences.
% BIRD further reduces the average ATE while retaining the same pipeline and
% calibration setting as the underlying baseline. It reuses the existing overlap
% predictions and requires no additional feed-forward inference.

\begin{table*}[t]
\centering
\scriptsize
\setlength{\tabcolsep}{2.6pt}
\caption{\textbf{Broader comparison on KITTI Odometry.}
ATE RMSE [m] $\downarrow$ after global alignment. Avg* excludes sequence 01.
\emph{Calib.} indicates whether the method requires camera calibration, and
\emph{Recon.} indicates the density of the produced reconstruction.
Results for DPV-SLAM, DROID-SLAM, MASt3R-SLAM, CUT3R, and Fast3R are taken
from~\cite{vggtlong}, those for FastVGGT from~\cite{fastvggt}, and those for
VGGT-Motion from~\cite{vggtmotion}, as no public implementation is available for the
latter. All remaining rows are obtained from our own experiments. Rows marked
full-transform follow the SwiftVGGT evaluation protocol.}
\label{tab:supp_slam_kitti}
\resizebox{\textwidth}{!}{%
\begin{tabular}{lcc ccccccccccc cc}
\toprule
Method & Calib. & Recon. & 00 & 01 & 02 & 03 & 04 & 05 & 06 & 07 & 08 & 09 & 10 & Avg & Avg* \\
\midrule
DPV-SLAM~\cite{dpvslam}
    & Yes & Sparse & 112.80 & 11.50 & 123.53 & 2.50 & 0.81 & 57.80 & 54.86 & 18.77 & 110.49 & 76.66 & 13.65 & 53.03 & 57.19 \\
DROID-SLAM~\cite{droidslam}
    & Yes & Semi-dense & 92.10 & 344.60 & 107.61 & 2.38 & 1.00 & 118.50 & 62.47 & 21.78 & 161.60 & 72.32 & 118.70 & 100.28 & 75.85 \\
MASt3R-SLAM~\cite{mast3rslam}
    & No & Dense & \multicolumn{11}{c}{Tracking lost} & -- & -- \\
CUT3R~\cite{cut3r}
    & No & Dense & OOM & OOM & OOM & 148.07 & 22.31 & OOM & OOM & OOM & OOM & OOM & OOM & -- & -- \\
Fast3R~\cite{fast3r}
    & No & Dense & \multicolumn{11}{c}{Out of memory} & -- & -- \\
FastVGGT~\cite{fastvggt}
    & No & Dense & \multicolumn{11}{c}{Out of memory} & -- & -- \\
\midrule
VGGT-Motion~\cite{vggtmotion}
    & No & Dense & 6.79 & 83.29 & 66.48 & 7.08 & 2.78 & 7.63 & 4.06 & 3.72 & 39.93 & 28.77 & 15.35 & 24.17 & 18.26 \\
VGGT-Long~\cite{vggtlong}
    & No & Dense & 8.65 & 57.17 & 53.31 & 8.92 & 4.48 & 9.78 & 4.67 & 2.64 & 74.32 & 32.23 & 27.78 & 25.81 & 22.68 \\
VGGT-Long + Ours
    & No & Dense & 8.81 & 51.28 & 45.13 & 10.35 & 1.73 & 8.04 & 6.12 & 2.72 & 50.71 & 31.29 & 14.57 & \textbf{20.98} & \textbf{17.95} \\
\midrule
SwiftVGGT~\cite{swiftvggt} (full-transform)
    & No & Dense & 8.17 & 102.54 & 36.50 & 8.21 & 4.88 & 11.95 & 8.89 & 5.01 & 64.69 & 44.14 & 26.19 & 29.20 & 21.86 \\
SwiftVGGT + Ours (full-transform)
    & No & Dense & 7.52 & 91.98 & 32.02 & 6.90 & 4.45 & 11.16 & 8.64 & 5.59 & 52.42 & 39.78 & 29.52 & 26.36 & 19.80 \\
\bottomrule
\end{tabular}%
}
\end{table*}

\begin{table*}[t]
\centering
\scriptsize
\setlength{\tabcolsep}{3pt}
\caption{\textbf{Broader comparison on the Waymo Open Dataset.}
ATE RMSE [m] $\downarrow$ over the nine evaluated segments.
\emph{Calib.} indicates whether the method requires camera calibration.
Per-segment results for DROID-SLAM, MASt3R-SLAM, CUT3R, and Fast3R are taken
from~\cite{vggtlong}, and those for VGGT-Motion from~\cite{vggtmotion};
averages for the cited baselines are recomputed over the nine segments evaluated
here, and therefore differ slightly from the averages reported in those works.
TL denotes tracking lost; the corresponding average is taken over the
remaining eight segments.}
\label{tab:supp_slam_waymo}
\resizebox{\textwidth}{!}{%
\begin{tabular}{lc ccccccccc c}
\toprule
Method & Calib. & 163453191 & 183829460 & 315615587 & 346181117 & 371159869 & 405841035 & 460417311 & 520018670 & 610454533 & Avg \\
\midrule
DROID-SLAM~\cite{droidslam}
    & Yes & 3.71 & 0.30 & 0.45 & 8.65 & 9.32 & 7.62 & 4.17 & TL & 0.26 & 4.31 \\
MASt3R-SLAM~\cite{mast3rslam}
    & No & 4.50 & 0.56 & 1.83 & 12.54 & 8.60 & 1.41 & 5.43 & 7.91 & 1.20 & 4.89 \\
CUT3R~\cite{cut3r}
    & No & 8.78 & 3.81 & 5.79 & 24.02 & 13.07 & 7.26 & 13.21 & 8.60 & 3.23 & 9.75 \\
Fast3R~\cite{fast3r}
    & No & \multicolumn{9}{c}{Out of memory} & -- \\
\midrule
VGGT-Motion~\cite{vggtmotion}
    & No & 1.35 & 0.14 & 0.40 & 3.10 & 2.00 & 1.08 & 2.16 & 3.93 & 0.12 & 1.59 \\
VGGT-Long~\cite{vggtlong}
    & No & 1.78 & 0.23 & 0.46 & 2.99 & 3.30 & 1.30 & 1.60 & 3.43 & 0.15 & 1.69 \\
VGGT-Long + Ours
    & No & 1.78 & 0.10 & 0.23 & 1.88 & 3.11 & 1.10 & 1.40 & 3.65 & 0.10 & \textbf{1.48} \\
\midrule
SwiftVGGT~\cite{swiftvggt} (full-transform)
    & No & 3.11 & 2.45 & 2.35 & 2.72 & 4.08 & 3.11 & 2.84 & 2.83 & 2.21 & 2.86 \\
SwiftVGGT + Ours (full-transform)
    & No & 3.33 & 2.14 & 2.32 & 2.49 & 4.31 & 2.98 & 3.03 & 2.73 & 2.23 & 2.84 \\
\bottomrule
\end{tabular}%
}
\end{table*}

\subsection{Per-Condition Results on Virtual KITTI 2}
\label{sec:supp_vkitti}

Table~\ref{tab:vkitti} of the main paper reports scene-level averages on Virtual KITTI 2.
Table~\ref{tab:supp_vkitti} provides the full per-condition results for the
five evaluated scenes and six appearance conditions. VGGT-Long is evaluated
using translation-only ATE, while SwiftVGGT follows its original
full-transform protocol.

\begin{table}[t]
\centering
\scriptsize
\setlength{\tabcolsep}{3.5pt}
\caption{\textbf{Per-condition ATE RMSE [m] $\downarrow$ on Virtual KITTI 2.}
Results are reported for five scenes under six appearance conditions, followed
by the corresponding scene-level and overall averages. Scene-level and overall averages are computed from the unrounded
per-condition values and may therefore differ slightly from averages
computed from the displayed entries.}
\label{tab:supp_vkitti}
\begin{tabular}{l cccccc}
\toprule
Method & Clone & Fog & Morning & Overcast & Rain & Sunset \\
\midrule
\multicolumn{7}{l}{\emph{Scene 01}} \\
VGGT-Long        & 2.56 & 2.16 & 2.69 & 1.88 & 2.34 & 3.63 \\
VGGT-Long + Ours & 2.32 & 1.73 & 2.20 & 1.70 & 2.16 & 2.90 \\
SwiftVGGT        & 2.38 & 10.33 & 2.21 & 2.10 & 2.16 & 3.00 \\
SwiftVGGT + Ours & 1.78 & 10.66 & 1.03 & 2.15 & 0.894 & 2.72 \\
\midrule
\multicolumn{7}{l}{\emph{Scene 02}} \\
VGGT-Long        & 0.139 & 0.207 & 0.177 & 0.199 & 0.210 & 0.169 \\
VGGT-Long + Ours & 0.158 & 0.199 & 0.184 & 0.214 & 0.208 & 0.194 \\
SwiftVGGT        & 0.711 & 0.706 & 0.711 & 0.679 & 0.734 & 0.712 \\
SwiftVGGT + Ours & 0.707 & 0.714 & 0.734 & 0.697 & 0.757 & 0.716 \\
\midrule
\multicolumn{7}{l}{\emph{Scene 06}} \\
VGGT-Long        & 0.201 & 0.259 & 0.191 & 0.222 & 0.215 & 0.188 \\
VGGT-Long + Ours & 0.200 & 0.240 & 0.175 & 0.220 & 0.222 & 0.188 \\
SwiftVGGT        & 0.342 & 0.362 & 0.338 & 0.339 & 0.332 & 0.315 \\
SwiftVGGT + Ours & 0.329 & 0.345 & 0.333 & 0.324 & 0.311 & 0.314 \\
\midrule
\multicolumn{7}{l}{\emph{Scene 18}} \\
VGGT-Long        & 0.625 & 1.01 & 0.813 & 0.936 & 0.653 & 0.394 \\
VGGT-Long + Ours & 0.308 & 0.681 & 0.458 & 0.639 & 0.527 & 0.309 \\
SwiftVGGT        & 1.10 & 1.02 & 1.14 & 0.924 & 1.21 & 0.815 \\
SwiftVGGT + Ours & 1.15 & 1.01 & 1.38 & 0.867 & 1.52 & 0.995 \\
\midrule
\multicolumn{7}{l}{\emph{Scene 20}} \\
VGGT-Long        & 3.24 & 6.33 & 2.63 & 2.68 & 2.71 & 3.64 \\
VGGT-Long + Ours & 1.48 & 2.56 & 1.82 & 1.56 & 2.02 & 1.74 \\
SwiftVGGT        & 2.99 & 5.48 & 2.24 & 4.66 & 2.73 & 5.91 \\
SwiftVGGT + Ours & 4.19 & 4.14 & 3.12 & 4.25 & 4.38 & 5.34 \\
\bottomrule
\end{tabular}

\vspace{0.5em}

\begin{tabular}{l cccccc}
\toprule
Method & 01 Avg & 02 Avg & 06 Avg & 18 Avg & 20 Avg & All Avg \\
\midrule
VGGT-Long        & 2.55 & 0.184 & 0.213 & 0.738 & 3.54 & 1.444 \\
VGGT-Long + Ours & 2.17 & 0.193 & 0.208 & 0.487 & 1.87 & \textbf{0.984} \\
SwiftVGGT        & 3.697 & 0.709 & 0.337 & 1.035 & 4.002 & 1.956 \\
SwiftVGGT + Ours & 3.206 & 0.721 & 0.326 & 1.154 & 4.238 & 1.929 \\
\bottomrule
\end{tabular}
\end{table}

% As shown in Table~\ref{tab:supp_vkitti}, BIRD reduces the overall average ATE
% of VGGT-Long from $1.444$~m to $0.984$~m, with particularly large improvements
% on Scenes 18 and 20. Improvements on Scenes 02 and 06 are smaller, where the
% baseline ATE is already low. For SwiftVGGT, the overall average decreases
% from $1.956$~m to $1.929$~m, although the effect varies across scenes and
% appearance conditions. These per-condition results provide a more detailed
% view of the scene-level averages reported in the main paper.
As shown in Table~\ref{tab:supp_vkitti}, BIRD reduces the overall average ATE
of VGGT-Long from $1.444$~m to $0.984$~m, with particularly large improvements
on Scenes 18 and 20. Changes on Scenes 02 and 06 are small, where the baseline
ATE is already low. For SwiftVGGT, the overall average decreases from
$1.956$~m to $1.929$~m, although the effect varies across scenes and
appearance conditions. These per-condition results provide a more detailed
view of the scene-level averages reported in the main paper.

\subsection{Indoor Evaluation on TUM RGB-D}
\label{sec:supp_tum}

We further evaluate BIRD on the TUM RGB-D benchmark~\cite{tum}, which contains
indoor handheld sequences with substantial rotational motion. Using $L=60$
and $O=30$, Table~\ref{tab:supp_tum} reports the per-sequence ATE results.
BIRD improves 15 of the 16 evaluated sequences and reduces the mean ATE from
$0.174$~m to $0.144$~m.

\begin{table}[t]
\centering
\scriptsize
\setlength{\tabcolsep}{3.4pt}
\caption{\textbf{Per-sequence ATE RMSE [m] $\downarrow$ on TUM RGB-D.}
Results are obtained with $L=60$ and $O=30$.
$\Delta$ and $\Delta\%$ are computed from the unrounded ATE values, so they
may not be exactly reproducible from the three-decimal entries shown.}
\label{tab:supp_tum}
\begin{tabular}{lrrrr}
\toprule
Sequence & VGGT-Long & + Ours & $\Delta$ & $\Delta\%$ \\
\midrule
\texttt{fr1\_360}          & 0.063 & 0.062 & $-0.001$ & $-1.4$ \\
\texttt{fr1\_desk}         & 0.061 & 0.060 & $-0.001$ & $-2.2$ \\
\texttt{fr1\_desk2}        & 0.060 & 0.050 & $-0.010$ & $-17.1$ \\
\texttt{fr1\_floor}        & 0.111 & 0.080 & $-0.031$ & $-27.8$ \\
\texttt{fr1\_plant}        & 0.062 & 0.057 & $-0.005$ & $-8.2$ \\
\texttt{fr1\_room}         & 0.171 & 0.153 & $-0.018$ & $-10.7$ \\
\texttt{fr1\_rpy}          & 0.037 & 0.039 & $+0.001$ & $+3.6$ \\
\texttt{fr1\_teddy}        & 0.124 & 0.122 & $-0.002$ & $-1.6$ \\
\texttt{fr1\_xyz}          & 0.053 & 0.051 & $-0.002$ & $-4.0$ \\
\texttt{fr2\_360\_kid}     & 1.007 & 0.747 & $-0.260$ & $-25.8$ \\
\texttt{fr3\_cabinet}      & 0.123 & 0.104 & $-0.019$ & $-15.4$ \\
\texttt{fr3\_large\_cab}   & 0.255 & 0.158 & $-0.097$ & $-38.1$ \\
\texttt{fr3\_nostructure}  & 0.122 & 0.120 & $-0.002$ & $-1.4$ \\
\texttt{fr3\_structure}    & 0.102 & 0.092 & $-0.010$ & $-9.4$ \\
\texttt{fr3\_walking\_rpy} & 0.152 & 0.147 & $-0.005$ & $-3.1$ \\
\texttt{fr3\_walking\_xyz} & 0.286 & 0.270 & $-0.016$ & $-5.5$ \\
\midrule
Avg (16) & 0.174 & \textbf{0.144} & $-0.030$ & $-17.1$ \\
\bottomrule
\end{tabular}
\end{table}

\paragraph{Boundary--interior contrast on TUM.}
We also examine whether the boundary--interior contrast observed on driving
sequences is present in indoor sequences. We repeat the positional residual
analysis on four TUM RGB-D sequences with loop closure disabled.
Table~\ref{tab:supp_tumcontrast} reports the boundary and interior residual
statistics for translation, rotation, and log-scale components.

\begin{table}[t]
\centering
\scriptsize
\setlength{\tabcolsep}{3.0pt}
\caption{\textbf{Boundary--interior contrast on TUM RGB-D.}
Results are computed over four indoor handheld sequences containing 123 chunk
pairs with $L=60$ and $O=30$. Translation is in meters, rotation in radians,
and the log-scale component is dimensionless. median~$\Delta$ is the paired
median of $B-I$ across chunk pairs and therefore differs from the difference
of the two marginal medians.}
\label{tab:supp_tumcontrast}
\resizebox{\linewidth}{!}{%
\begin{tabular}{lccccc}
\toprule
Component & median $B$ & median $I$ & median $\Delta$ & $B>I$ & Wilcoxon $p$ \\
\midrule
Translation & 0.01070 & 0.00560 & $+0.00535$ & 93.5\% & $3.6\times10^{-19}$ \\
Rotation    & 0.00825 & 0.00373 & $+0.00348$ & 91.1\% & $9.0\times10^{-19}$ \\
Log-scale   & 0.00558 & 0.00278 & $+0.00298$ & 87.8\% & $3.8\times10^{-16}$ \\
\bottomrule
\end{tabular}%
}
\end{table}

As shown in Table~\ref{tab:supp_tumcontrast}, the median boundary residual is
larger than the median interior residual for all three components. The
boundary residual is larger for $93.5\%$ of chunk pairs in translation,
$91.1\%$ in rotation, and $87.8\%$ in log-scale. Together with the ATE
improvements in Table~\ref{tab:supp_tum}, these results show that the
boundary--interior contrast is also observed in indoor handheld sequences and
that BIRD remains effective in this setting.

\subsection{Reconstruction Quality}
\label{sec:supp_recon}

BIRD modifies the alignment between adjacent chunks rather than the geometry
predicted within each chunk. We therefore additionally evaluate whether this
alignment refinement is reflected in the quality of the final 3D
reconstruction obtained by merging all chunks.

On Waymo, we merge the reconstructed point clouds from each sequence and
compare them against the accumulated LiDAR point cloud. The predicted camera
trajectory is first globally aligned to the ground-truth trajectory using a
Sim(3) transform, and the same transform is applied to the reconstructed point
cloud. We then apply the same ICP refinement to both the baseline and BIRD
reconstructions, using a maximum correspondence distance of $2.0$~m.
Reconstruction quality is evaluated using Accuracy, Completeness, and Chamfer
distance, where lower values are better.

\begin{table}[t]
\centering
\small
\caption{\textbf{Dense reconstruction quality on Waymo.}
The accumulated LiDAR point cloud is used as ground-truth geometry.
The same ICP refinement with a maximum correspondence distance of $2.0$~m
is applied to both methods. All metrics are in meters and lower is better.}
\label{tab:supp_recon}
\begin{tabular}{lccc}
\toprule
Method & Accuracy & Completeness & Chamfer \\
\midrule
VGGT-Long        & 0.480 & 3.288 & 1.884 \\
VGGT-Long + Ours & \textbf{0.419} & \textbf{3.197} & \textbf{1.808} \\
\bottomrule
\end{tabular}
\end{table}

As shown in Table~\ref{tab:supp_recon}, BIRD reduces the Accuracy from
$0.480$~m to $0.419$~m, the Completeness from $3.288$~m to $3.197$~m,
and the Chamfer distance from $1.884$~m to $1.808$~m. These results show that the
alignment refinement provided by BIRD also improves the quality of the final
3D reconstruction.

\section{Failure Cases}
\label{sec:supp_failures}

% On KITTI, BIRD improves 7 of the 11 evaluated sequences, while the remaining
% 4 sequences show small increases in ATE.
On KITTI, BIRD improves 7 of the 11 evaluated sequences, while the remaining
4 sequences show increases in ATE.
The median baseline ATE is
$32.23$~m for the improved sequences and $6.7$~m for the non-improved
sequences, 
showing that the improved sequences have substantially higher baseline
trajectory error in this evaluation.
% indicating that larger gains are associated with higher baseline
% trajectory error.

When the baseline ATE is already low, the benefit of the additional refinement
is more limited, and a small increase in ATE is observed on some sequences.
Overall, BIRD tends to provide larger improvements on sequences with larger
trajectory drift, while the gains are smaller when the baseline alignment is
already accurate.

% \subsection{Ground-Truth-Free Diagnostic Gate}
% \label{sec:supp_gate}

% As an analysis of this failure mode, we evaluate a scene-level gate that
% applies BIRD only when the fraction of per-position residual directions
% opposing the consensus is below a fixed threshold. This diagnostic is not part
% of the proposed method and is reported only to characterize when the
% refinement is likely to be beneficial.

% \begin{table}[t]
% \centering
% \small
% \caption{\textbf{Ground-truth-free gate on the diagnostic KITTI pool.}
% Mean improvement [m] $\uparrow$, worst regression [m] $\downarrow$.}
% \label{tab:supp_gate}
% \begin{tabular}{lccc}
% \toprule
% Variant & Mean impr. & Worst regr. & \# degraded \\
% \midrule
% BIRD (always on)     & $-0.115$ & 4.014 & 9 \\
% Gate ($\tau=0.24$)   & 0.233 & \textbf{0.000} & \textbf{0} \\
% Oracle (hard)        & 0.348 & 0.000 & 0 \\
% Oracle (soft)        & 0.352 & 0.000 & 0 \\
% \bottomrule
% \end{tabular}
% \end{table}

% The gate removes all degraded cases in this diagnostic pool and recovers
% approximately two thirds of the soft-oracle headroom. We do not include it in
% BIRD because the diagnostic was calibrated and evaluated only on the available
% KITTI per-position dumps.

% =====================================================================
\section{Additional Qualitative Results}
\label{sec:supp_qual}

\begin{figure*}[!htbp]
\centering
\includegraphics[width=0.8\textwidth]{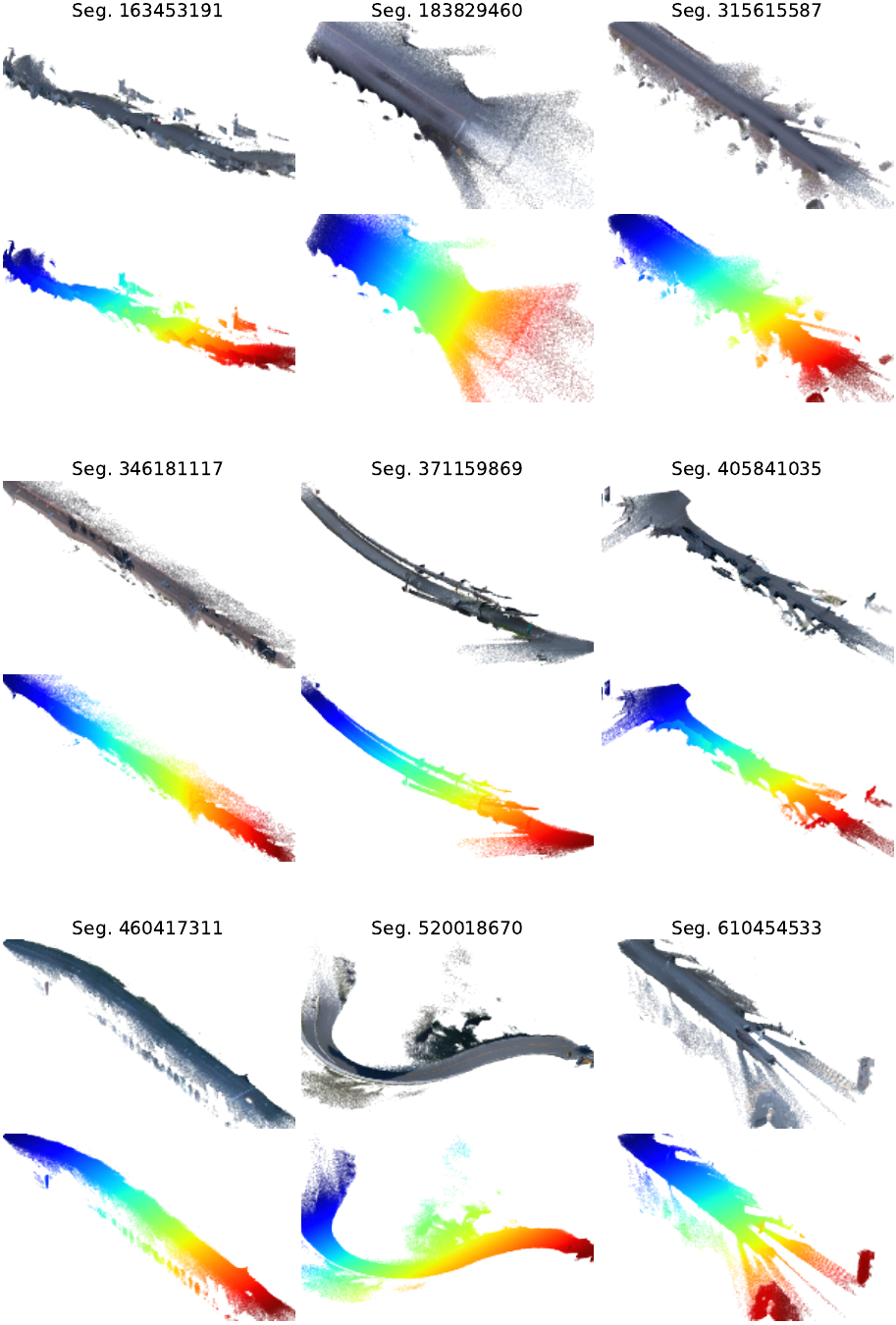}
\caption{\textbf{Visualization of dense 3D reconstruction on the Waymo Open
Dataset.}
Reconstructions obtained with VGGT-Long + Ours are shown in RGB color (top)
and colored by height (bottom).}
\label{fig:supp_qual_waymo}
\end{figure*}

\begin{figure*}[!htbp]
\centering
\includegraphics[width=\textwidth]{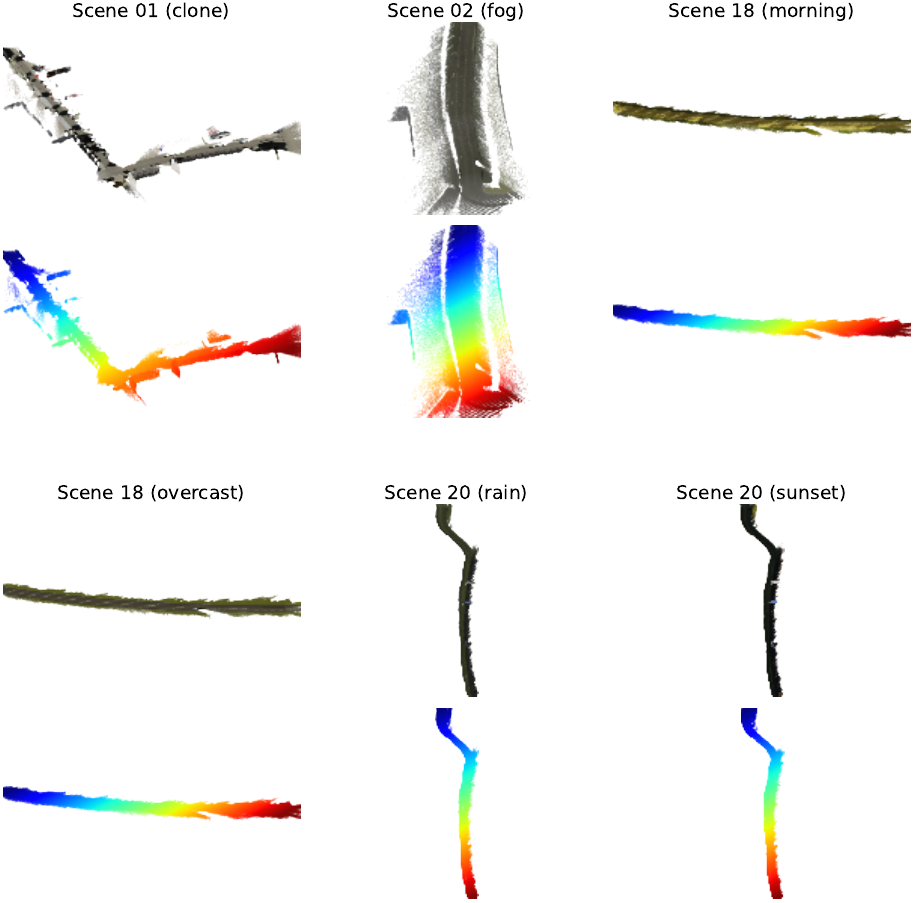}
\caption{\textbf{Visualization of dense 3D reconstruction on Virtual KITTI 2.}
Reconstructions obtained with VGGT-Long + Ours are shown in RGB color (top)
and colored by height (bottom).}
\label{fig:supp_qual_vkitti}
\end{figure*}

We provide additional qualitative dense reconstruction results on the Waymo
Open Dataset~\cite{waymo} and Virtual KITTI~2~\cite{vkitti2} in
Figures~\ref{fig:supp_qual_waymo} and~\ref{fig:supp_qual_vkitti}. For both
datasets, we show the refined reconstructions in RGB color and a height-based
color map. These results provide additional qualitative examples of the
reconstructed geometry across different long driving sequences.

% =====================================================================
% =====================================================================
\section{Implementation Details and Runtime}
\label{sec:supp_impl}

\subsection{Configurations}
\label{sec:supp_config}

Table~\ref{tab:supp_hyper} summarizes the experimental configurations and
the main parameters used for BIRD. For VGGT-Long, we use a chunk size of
$L=60$ and an overlap size of $O=30$. SwiftVGGT follows its original
dataset-specific chunk configuration with an overlap size of $O=30$.
All feed-forward inference is performed in bfloat16 precision.

For direction estimation, VGGT-Long uses the first, center, and last
positions of the overlap, $\{1,O/2,O\}$, while SwiftVGGT uses four evenly
spaced positions. Magnitude estimation uses the center position of the
overlap for VGGT-Long and a single interior position for SwiftVGGT. For
per-position alignment, we use a robust threshold of $0.003$ and five
iterations for both backbones. The damping factor is set to $\lambda=1.0$
for VGGT-Long. For SwiftVGGT, we use $\lambda=1.0$ on KITTI and Waymo and
$\lambda=0.5$ on Virtual KITTI 2. The same settings are used for all
sequences within each backbone and dataset, without sequence-specific
tuning.

\begin{table*}[t]
\centering
\small
\caption{\textbf{Configuration summary for the reported experiments.}
Overlap positions are indexed as $r\in\{1,\ldots,O\}$, following the main
paper.}
\label{tab:supp_hyper}
\resizebox{0.8\textwidth}{!}{%
\begin{tabular}{lll}
\toprule
Parameter & VGGT-Long & SwiftVGGT \\
\midrule
Chunk size $L$
& 60 frames
& official dataset-specific configuration \\
Overlap size $O$
& 30 frames
& 30 frames \\
Inference precision
& bfloat16
& bfloat16 \\
\midrule
Direction set $\mathcal{S}_{\mathrm{dir}}$
& $\{1,O/2,O\}$
& four evenly spaced positions \\
Magnitude set $\mathcal{S}_{\mathrm{mag}}$
& center position, $\{O/2\}$
& one interior position \\
Per-position robust threshold
& 0.003
& 0.003 \\
Per-position iterations
& 5
& 5 \\
Damping $\lambda$
& 1.0
& 1.0 (KITTI/Waymo), 0.5 (vKITTI 2) \\
\bottomrule
\end{tabular}%
}
\end{table*}

\paragraph{Evaluation protocol.}
VGGT-Long-based methods are evaluated using translation-only ATE, whereas
SwiftVGGT follows its original full-transform ATE protocol. We therefore
report the SwiftVGGT results separately from the main VGGT-Long comparison.

\subsection{Runtime and Memory}
\label{sec:supp_runtime}

Runtime and memory are measured on a single NVIDIA RTX 4090 GPU.
Table~\ref{tab:supp_runtime} reports the per-stage runtime and peak GPU memory
on KITTI sequence 06, which contains 1101 frames and 35 chunks. BIRD reuses
the overlap point maps already produced by the feed-forward backbone and
therefore requires no additional feed-forward inference.

\begin{table*}[t]
\centering
\small
\caption{\textbf{Per-stage runtime and peak GPU memory on KITTI sequence 06.}
The sequence contains 1101 frames and 35 chunks.
BIRD builds on the full-overlap alignment $T_{\text{full}}$ (Eq.~\ref{eq:tfull}),
so the full-overlap IRLS stage is executed in both settings; the BIRD row reports
only the additional cost of the per-position alignments and the fused update.
Timings are from a single run, so stages unaffected by BIRD may differ by a few seconds.
Only the itemized stages are listed; a constant $\sim$25\,s of initialization and
result I/O is included in the total for both columns.}
\label{tab:supp_runtime}
\resizebox{0.65\textwidth}{!}{%
\begin{tabular}{lrrr}
\toprule
Stage & Baseline & + Ours & Peak GPU \\
\midrule
Loop detection            & 25.8 s & 25.4 s & 2.10 GB \\
VGGT model load           & 23.5 s & 18.3 s & 9.83 GB \\
VGGT forward (per-chunk)  & 2.2 min & 2.2 min & 12.31 GB \\
VGGT forward (loop-chunk) & 22.3 s & 22.4 s & 10.68 GB \\
% Chunk-pair I/O            & 2.6 s & 4.3 s & 8 MB \\
% Full-overlap IRLS         & 1.7 min & -- & 8 MB \\
% BIRD refinement           & -- & 2.2 min & 8 MB \\
Chunk-pair I/O                          & 2.6\,s   & 4.3\,s   & 8\,MB \\
Chunk alignment: full-overlap IRLS      & 1.7\,min & 1.7\,min & 8\,MB \\
\quad\textcolor{gray}{$\hookrightarrow$} BIRD refinement (additional) & --  & 0.5\,min & 8\,MB \\
Loop Sim(3) estimation    & 36.9 s & 30.2 s & 8 MB \\
Loop pose-graph optimize  & 1.8 s & 1.0 s & 8 MB \\
\midrule
Total                     & 6.2 min & 6.5 min & 12.31 GB \\
\bottomrule
\end{tabular}%
}
\end{table*}

As shown in Table~\ref{tab:supp_runtime}, the end-to-end runtime increases
from $6.2$ to $6.5$ minutes with BIRD, while the peak GPU memory remains
unchanged at $12.31$~GB. Thus, BIRD introduces a small runtime overhead
without increasing the peak memory usage or requiring additional
feed-forward inference.

\end{document}